\documentclass[10pt,twocolumn,letterpaper]{article}

\usepackage[pagenumbers]{iccv} 

\definecolor{iccvblue}{rgb}{0.21,0.49,0.74}
\usepackage[pagebackref,breaklinks,colorlinks,allcolors=iccvblue]{hyperref}

\definecolor{crimson}{rgb}{0.86, 0.08, 0.24}

\usepackage{multirow}
\usepackage{colortbl}
\usepackage{pifont}
\usepackage[normalem]{ulem}
\usepackage{multirow}
\usepackage{mathtools, nccmath}

\def\paperID{14432} 
\def\confName{ICCV}
\def\confYear{2025}

\title{RNDP-MAE: Multi-scale Contrastive 3D Representation Learning from Point Clouds and RGB-D Images with Masked Autoencoders}

\author{Shihab Aaqil Ahamed\(^{1,2}\) \quad Akthas Absar\(^1\) \quad Shanaka Liyanaarachchi\(^{1}\) \quad Chathurya Wijethunga\(^1\) \\
Mohamed Afham\(^{3}\) \quad Muhammad Haris Khan\(^{2}\) \quad Ranga Rodrigo\(^1\) \\
\(^1\)Dept. of Electronic and Telecommunication Engineering, University of Moratuwa, Sri Lanka \\
\(^2\)Mohamed bin Zayed University of Aritificial Intelligence, Abu Dhabi, UAE \\ \(^3\)Technical University of Darmstadt, Germany\\
{\tt\small \href{mailto:shihabaaqilahamed@gmail.com}{shihabaaqilahamed@gmail.com}}
}

\begin{document}
\maketitle
\begin{abstract}

Existing point cloud-based Masked Autoencoders (MAEs) often focus either on RGB images or depth data in isolation, failing to fully leverage the rich, complementary information present in corresponding rendered RGB-D (RGB and depth) images. These RGB-D images capture both colour and geometric features that are crucial for distinguishing semantically similar objects.
To address this limitation, we propose \textbf{RNDP-MAE}, a self-supervised MAE pre-training framework that integrates multi-scale point clouds with RGB-D images to maximize mutual multi-scale 3D-2D feature correspondence. 
Our approach adopts two strategies, first, 2D semantic-guided masking with 2D-semantic reconstruction to distil learned 2D semantic knowledge from depth data into 3D point clouds.
Second, multi-scale contrastive learning to enforce 3D-2D correspondence by maximizing agreement between visible token embeddings learned from point clouds and RGB images in shared multi-scale feature space. This joint learning objective extracts geometric and colour features by combining the 3D-2D feature correspondence across modalities crucial for acquiring rich label-free learning
supervisory signals from point clouds and images in a self-supervised fashion.
Extensive experiments demonstrate that the proposed method surpasses the state-of-the-art approaches. Furthermore, ablation studies highlight the significance of using RGB-D images in conjunction and validate the potency of RNDP-MAE in capturing 3D-2D feature correspondences for transferable 3D representation learning.

\end{abstract}

\section{Introduction}
\label{sec:intro}

\begin{figure}[t!]
\vspace{-5pt}
\centering
\includegraphics[width=\linewidth]{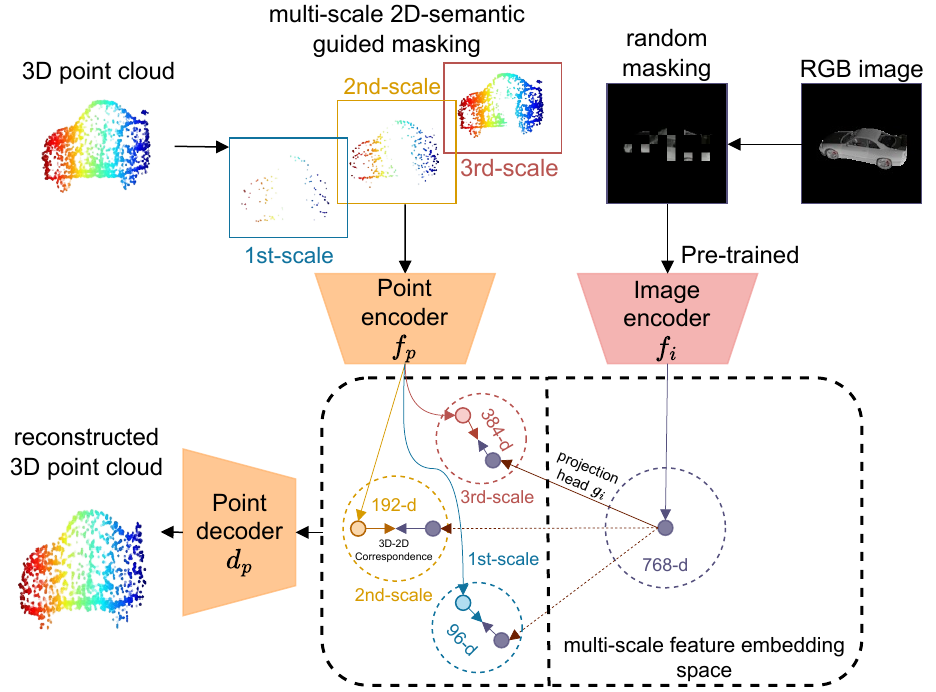}
\vspace{-10pt}
\captionsetup{font=footnotesize}
\caption{\textbf{An illustration of the proposed approach.} Given a 3D point cloud of an object and its corresponding rendered RGB image from random camera views, RNDP-MAE enforces multi-scale 3D-2D feature correspondence of visible token embeddings from the point cloud and RGB image is achieved via self-supervised contrastive learning while 2D semantic-guiding point cloud masking by learned 2D semantic knowledge
from depth data. This facilitates transferable 3D representations, which can be utilized for 3D object classification and part segmentation. Note that the RGB images shown on the right and depth data are directly rendered~\cite{xu2019disn} and projected~\cite{goyal2021revisiting,zhang2022pointclip} from the available 3D point clouds, respectively.
}
\label{fig:report}
\vspace{-20pt}
\end{figure}

Learning transferable representations from 3D point clouds remains a challenging problem due to their sparse, unordered, and irregular nature, making them greatly benefit from self-supervised learning (SSL). Existing SSL methods in 3D vision adopt various strategies, including generative modelling~\cite{wu2016learning,achlioptas2018learning,ople2021adjustable}, reconstruction-based approaches~\cite{sauder2019self,wang2021unsupervised}, diverse pretext tasks~\cite{poursaeed2020self,sun2022self,fan2022self}, and contrastive learning techniques~\cite{huang2021spatio,sanghi2020info3d,xie2020pointcontrast,zhang2021self}. Recently, masked autoencoders (MAEs)~\cite{pang2022masked,zhang2022point,jiang2023masked,zhang2023learning,guo2023joint,chen2023pimae} have demonstrated remarkable success in self-supervised pre-training across various 3D vision tasks. Additionally, multimodal SSL, particularly cross-modal learning, has emerged as a promising direction by leveraging complementary information from diverse modalities such as RGB images~\cite{afham2022crosspoint,chen2023pimae} or depth maps~\cite{zhang2023learning}. In combination with these, several works have explored multi-modal learning, benefiting from the RGB rendering~\cite{xu2019disn} and depth projection~\cite{goyal2021revisiting,zhang2022pointclip}, these efforts often treat the modalities independently, overlooking their inherently complementary nature. Despite the progress in both contrastive learning and
masked autoencoding, there remains a gap in effectively integrating multimodal information and leveraging the benefits of transformer-powered mask autoencoders in conjunction with contrastive learning to align point clouds and images for transferable 3D representation learning. Based on the strong foundations of point cloud masked autoencoding, we want to leverage the rich, complementary information available in other modalities to better the 3D representation learning. 

Existing multimodal SSL approaches for point cloud representation learning can be categorized into contrastive learning-based methods and transformer-powered masked autoencoders (MAEs). Early works, such as CrossPoint~\cite{afham2022crosspoint} and CrossNet~\cite{wu2023self}, applied both intra-modal and cross-modal contrastive learning to establish 3D-2D feature correspondences between point clouds and images. However, contrastive learning techniques~\cite{chen2020simple,chen2021empirical,liu2020p4contrast,xie2020pointcontrast,afham2022crosspoint,wu2023self} in 3D vision often encounter several challenges, including negative sampling biases, reliance on extensive augmentations to enforce invariance, and difficulties in capturing the hierarchical structure of point clouds, limiting their generalization to real-world scenarios~\cite{chuang2020debiased,hong2021unbiased,zhao2021graph}. Compared with this, transformer-based MAEs have shown superior performance in SSL with an attention mechanism by effectively capturing long-range dependencies and modelling inductive biases without relying heavily on augmentations. With this success, however, current 3D MAEs~\cite{zhang2022point,pang2022masked,zhang2023learning,guo2023joint,chen2023pimae} primarily operate on sparse point clouds or integrate them with either RGB or depth images in isolation. Despite notable progress in MAEs, current approaches often fail to exploit the complementary nature of colour (colour gradients, patterns) and geometric (outline borders, textured edges, and fine geometric detail) features present in RGB-D (RGB and depth) data and fail to incorporate contrastive learning effectively to align point clouds and images. This limitation overlooks the well-known correlation between colour and depth information, limiting the model's capacity to capture 3D-2D feature correspondence and utilize depth information for transferable representation learning.

Our work integrates multimodal data, point clouds and RGB-D images to make use of their colour and geometric features for improved 3D representation learning. To this end, we propose \textbf{RNDP-MAE}, an end-to-end self-supervised contrastive MAE framework that integrates visible token embeddings of multi-scale point clouds with those of RGB-D images in feature space. The goal of our work is to adopt 2D semantic guided masking for point clouds with learned semantic knowledge from depth maps while capturing 3D-2D feature correspondence of visible token embeddings from point clouds and corresponding RGB images. Specifically, we leverage a pre-trained MAE~\cite{he2022masked} for the RGB image branch and exploit adaptive masking with different ratios (80\%--point clouds and 75\%--RGB images) to learn representations that effectively integrate geometric and colour features. As shown in Fig.~\ref{fig:report}, our approach is 2D semantic-guide point cloud masking and embedding visible tokens from point clouds and corresponding RGB images close to each other in the shared feature space, establishing intricate relationships between high-level visual and semantic 
tokens. 

This design is encouraged by the intuition behind human depth perception, where visual concepts learned from 2D images can naturally extend to the 3D world with depth information~\cite{sutton2000advances}. For example, when a person observes an object in a 2D image, he or she can easily recognize it in 3D, since depth provides additional cues to enable 3D perception. In other words, colour and geometric features obtained from random-view rendering and projection of point clouds as RGB-D images can be effectively integrated to capture rich, complementary information. This perception can be carried over to practical real-world applications, 
where 3D-2D feature integration can greatly facilitate transferable 3D representation learning. In particular, RNDP-MAE follows a joint objective of 2D semantic-guided point cloud masking from depth maps and feature embedding of visible tokens from point clouds and RGB images close together in the multi-scale feature space to capture the 3D-2D correspondence between point clouds, depth maps and RGB images while effectively capturing complementary colour and geometric features across modalities. 

Our joint 2D semantic-guided masking and contrastive learning objective is designed to enforce RNDP-MAE to achieve the following desired results: (a) capture distinguished semantically similar patterns in point clouds from RGB-D data e.g., fine-grained part-level semantic attributes of objects (wooden vs metal chairs); (b) acquire spatial and semantic knowledge about points clouds by leveraging learned semantic knowledge from depth maps to guide point cloud masking, while we establish 3D-2D feature correspondences between feature embeddings of visible tokens from point clouds and RGB images to extract both colour and geometric features; (c) encode point cloud features as a centroid relative to RGB-D image features, thus promoting 3D-2D feature integration; and (d) 
does not rely on explicit negative pairs similar to existing contrastive learning frameworks. 
In particular, our approach benefits from hard positive pairs generated through rendering and projecting point clouds as RGB-D data.

\noindent\textbf{Our contributions are summarized as follows:}
\begin{itemize}
\item presenting RNDP-MAE, a self-supervised MAE pre-training framework that integrates spatial, colour, and geometric features from multimodal data, point clouds and RGB-D data to learn rich, complementary information.
\item adopting two strategies for 3D-2D feature integration: first, 2D semantic-guided masking with 2D-semantic reconstruction to distil learned 2D semantic knowledge from depth maps. 
Second, multi-scale contrastive learning facilitates 3D-2D correspondence of objects from RGB images. 
\item Extensive experiments on benchmark datasets 
show that RNDP-MAE outperforms previous SSL methods. We further provide comprehensive ablation studies to validate the efficacy of our approach and demonstrate the contribution of 2D-guided masking and contrastive learning. 
\end{itemize}

\section{Related Work}
\label{sec:related} 

\textbf{3D Representation Learning.} 
Self-supervised learning (SSL) has emerged as a powerful paradigm for 3D point cloud representation learning by reducing reliance on manual annotations.
Early SSL approaches exploit generative modelling, including generative adversarial networks (GANs)~\cite{achlioptas2018learning,han2019view,wu2016learning} and autoencoders~\cite{eckart2021self,han2019multi,li2018so,yang2018foldingnet,zhao20193d}, to reconstruct point clouds by learning latent representations. Encoder-decoder frameworks
introduced various pretext self-supervision tasks, such as point rearrangement~\cite{sauder2019self}, part occlusion~\cite{wang2021unsupervised}, rotation~\cite{poursaeed2020self}, downsampling~\cite{li2019pu}, and codeword encoding~\cite{yang2018foldingnet} followed by recovering the point clouds from the transformed version to learn the representation. Beyond generative models, contrastive learning has proven effective for aligning local-global relations~\cite{fu2022distillation,rao2020global}, temporal frames~\cite{huang2021spatio}, and augmented viewpoints~\cite{xie2020pointcontrast} across 3D data pairs.
Unlike existing work that applies contrastive learning to whole-frame features, our approach introduces multi-scale contrastive learning on visible token feature embeddings of point clouds and RGB images from MAEs by mapping closer in feature space to learn colour features, establishing fine-grained 3D-2D correspondence yielding a better representation capability.

\noindent \textbf{Masked Autoencoders (MAEs) for 3D Vision.} Inspired by masked language modelling~\cite{zhao20193d} and masked image modelling (MIM)~\cite{he2022masked,xie2022simmim}, masked point modelling~\cite{dong2022autoencoders,fu2024pos,jiang2023masked,liu2022masked} has been adopted to 3D vision. Point-BERT~\cite{yu2022point} utilizes pre-trained tokenizers to encode discrete cluster tokens, while MAEs involve masking tokens and force reconstructing them from visible ones. 
Recently, MAEs~\cite{pang2022masked,zhang2022point,jiang2023masked,zhang2023learning,guo2023joint,chen2023pimae} have gained prominence in SSL,
enabling computationally efficient pre-training with higher masking ratios. 
Various masking techniques---random masking~\cite{zhang2022point}, 2D-guided masking~\cite{zhang2023learning}, and complementary masking (reversed masking pattern)~\cite{chen2023pimae}---play a crucial role in MAEs. However, 
a single masking technique may not fit across all datasets due to the diversity, acquisition conditions, and informative regions, necessitating adaptive masking strategies.
In 3D Vision, Point-MAE~\cite{pang2022masked} and MAE3D~\cite{jiang2023masked} extended self-supervised MAE pre-training to point clouds. Point-M2AE~\cite{zhang2022point} introduced multi-scale hierarchical MAE transformer architecture for improved representation learning. I2P-MAE~\cite{zhang2023learning} further incorporated hierarchical transformers and 2D pre-trained knowledge to guide point cloud masking and reconstruction through 2D semantic-guided masking and semantic reconstruction from depth maps. Joint-MAE further utilizes the correlated information between 2D and 3D modalities, and PiMAE~\cite{chen2023pimae} maximizes the aligning of RGB images with point clouds with MAE pre-training. However, existing approaches fail to fully exploit the complementary nature of point clouds and RGB-D data, limiting the potential of multimodal 3D vision SSL, a gap that our work aims to bridge with multi-scale hierarchical transformers. 

\noindent \textbf{Multi-Modal Representation Learning.} Multi-modal learning, particularly cross-modal learning, can yield rich learning signals from different modalities, which can process
semantic information for a given context easily. 
CLIP~\cite{radford2021learning} aligns 
image and text modalities by maximizing cosine similarity to learn multimodal embedding space. More recently, pre-trained CLIP models~\cite{radford2021learning} have been adopted for zero-shot 3D recognition~\cite{guo2023calip,zhang2022pointclip,zhu2023pointclip} and depth estimation~\cite{zhang2022can}, enabling cross-modal 3D-2D knowledge transfer.
DepthContrast~\cite{zhang2021self} introduced a joint learning approach with point clouds and voxels. However, 2D images yield hard positive samples than 3D voxels or grids. Further,~\cite{chenfeng2021image2point} utilizes pre-trained 2D knowledge on 3D point cloud understanding by filter inflation. 
CrossPoint~\cite{afham2022crosspoint} proposes an image-point contrastive learning framework. Image2Point~\cite{chenfeng2021image2point} leverages pre-trained 2D knowledge for 3D understanding via filter inflation, while CLIP2Point~\cite{huang2023clip2point} projects point clouds into 2D images for knowledge transfer using handcrafted prompts. However, this approach often requires domain-specific heuristics and may not be optimal across diverse tasks. TAP~\cite{wang2023take} renders pose-conditioned 2D synthetic views from point clouds, and GPM~\cite{li2024general} converts point cloud clusters into discrete tokens. CrossVideoMAE~\cite{ahamed2025crossvideomae} aligns video and static frame representations through contrastive masked autoencoding, while SENCA-st~\cite{liyanaarachchi2026senca} fuses histopathology images and spatial transcriptomics via neighborhood cross-attention, though both rely on paired cross-modal data. Moreover, MultiMAE~\cite{bachmann2022multimae} aligns various modalities of RGB images, depth images, and semantic segmentation with MAE. Image2Point~\cite{chenfeng2021image2point} leverages pre-trained 2D knowledge for 3D understanding via filter inflation, while CLIP2Point~\cite{huang2023clip2point} projects point clouds into 2D images for knowledge transfer using handcrafted prompts. However, this approach often requires domain-specific heuristics and may not be optimal across diverse tasks. TAP~\cite{wang2023take} renders pose-conditioned 2D synthetic views from point clouds, and GPM~\cite{li2024general} converts point cloud clusters into discrete tokens. 
In particular, 
there is no single masking technique and pre-training objective effectively transfers learned knowledge to all possible downstream tasks. Therefore, our work applies adaptive 2D-semantic guided masking and random masking (due to random view rendering) for point clouds and RGB images. Inspired by the multi-modal MAEs~\cite{zhang2023learning,guo2023joint,chen2023pimae} and contrastive learning~\cite{afham2022crosspoint,wu2023self} in 3D vision, we fully incorporate MAE pre-training with contrastive learning for multi-modal representation learning to make use of their potential for transferable 3D representation learning. Compared with the existing approaches, our work
is designed to 2D semantic-guide 3D point cloud masking from depth maps 
and enforcing visible tokens embedding from point clouds and RGB images to be mapped closer in the multi-scale feature space.

\section{Proposed Method}
\label{sec:method}

\begin{figure*}[h!]
\vspace{-15pt}
\centering
\includegraphics[width=\textwidth]{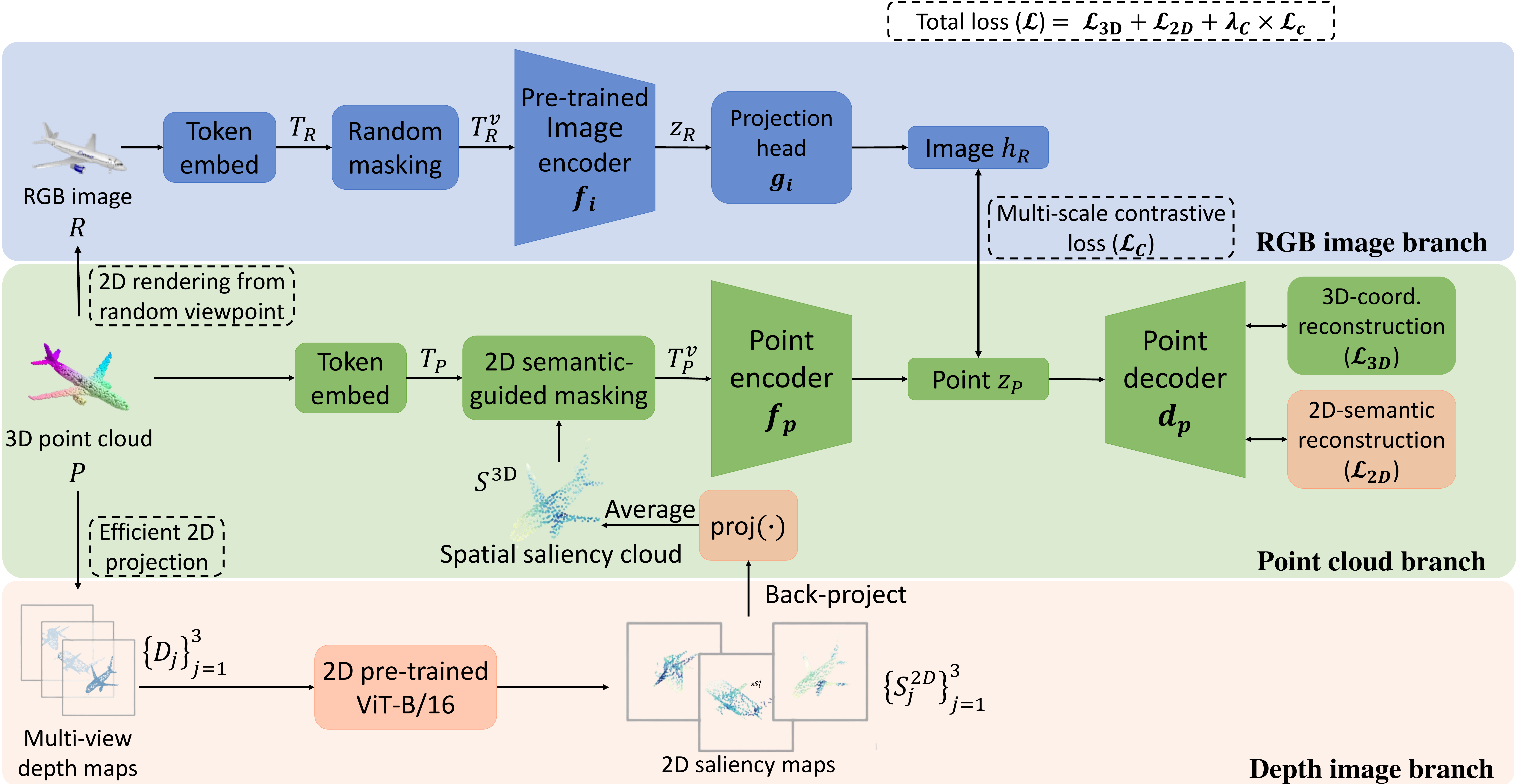}
\vspace{-10pt}
\captionsetup{font=footnotesize}
\caption{\textbf{Overview of the RNDP-MAE pre-training framework.} The framework consists of three branches. (1) Point cloud branch---samples and clusters point cloud data into tokens and applies 2D-semantic guided masking by learned 2D semantic knowledge from depth data
; (2) RGB image branch---samples and patches image data into tokens, applies random masking, and encodes visible tokens with a pre-trained image encoder~\cite{he2022masked} to align features with multi-scale point cloud features; (3) Depth image branch---utilizes a 2D pre-trained ViT-B/16 to process multi-view depth maps, generating spatial saliency cloud that semantically guides masking in the point cloud branch. The model is jointly pre-trained across point cloud and RGB image data using masked autoencoding with 2D-semantic guided masking and contrastive learning objectives. This design enables the transfer of learned colour and geometric knowledge from RGB-D images to corresponding point clouds to capture fine-grained 3D-2D correspondence. We discard the RGB image branch for downstream tasks and use only the point encoder as the backbone.}
\label{fig:architecture}
\vspace{-10pt}
\end{figure*} 


We propose a self-supervised MAE pre-training framework that integrates 2D semantic-guided masking with contrastive learning for transferable 3D representation learning. Fig.~\ref{fig:architecture} shows the overall architecture of the RNDP-MAE 
framework. 
The goal is to pre-train a point encoder \(f_p(\cdot)\) by leveraging RGB-D images to capture 2D spatial semantic priors and establish 3D-2D correspondence. Our architecture comprises three branches: 1. point-cloud branch, which applies 2D-guided masking and reconstructs 3D coordinates based on a guided masked autoencoder; 2. depth image branch, which utilizes a 2D pre-trained ViT-B/16 to generate spatial saliency cloud which guides the point cloud masking process; and 3. RGB image branch, which generates feature embeddings from visible tokens of RGB rendering of the point cloud using a pre-trained image encoder \(f_i(\cdot)\)~\cite{he2022masked}. We define three loss functions: 3D coordinate reconstruction loss ($\mathcal{L}_{3D}$), 2D semantic reconstruction loss ($\mathcal{L}_{2D}$),
and multi-scale contrastive loss ($\mathcal{L}_{C}$) between visible token feature embeddings from point clouds and their corresponding RGB images. This design enables 3D-2D correspondence by effectively integrating information from point cloud, depth, and RGB modalities.

\textbf{Preliminaries.} Suppose given a dataset \(\mathcal{D}=\{(P_i, R_i, D_i)\}_{i=1}^{|\mathcal{D}|}\), where each sample consists of a point cloud \(P_i \in \mathbb{R}^{N \times 3}\) and corresponding RGB image and depth image $R_i, D_i \in \mathbb{R}^{H \times W \times 3}$. Note that the rendered RGB image $R_i$ is obtained
by capturing $P_i$ from a random viewpoint, and the depth image $D_i$ is generated by projecting $P_i$ onto three orthogonal planes. We tokenize point cloud and RGB images into discrete token sequences.
In their masked versions, we denote the visible tokens as $P^v_i$, $R^v_i$, respectively. We encode these tokens using the point encoder \(f_p(\cdot)\) and image encoder \(f_i(\cdot)\), followed by an MLP projection head \(g_i(\cdot)\) to align features.  Our goal is to pre-train \(f_p(\cdot)\) in a self-supervised fashion to be effectively transferable to downstream tasks. After pre-training, we discard the RGB image branch and retain only \(f_p(\cdot)\) as the backbone for downstream tasks.

\subsection{Point Cloud Masked Autoencoding}
\label{sec:pointmae}
Our point cloud representation uses point cloud masked autoencoding within the point cloud branch (Fig.~\ref{fig:architecture}) with the crucial addition of multi-scale contrastive loss. This branch consists of a token embedding, a point encoder, a point decoder, and a head for reconstructing masked 3D coordinates. 

\textbf{Token embedding:} Given a raw point cloud $P$,
we first apply the Farthest Point Sampling (FPS) algorithm to downsample it to $M$ points, denoted as $P^T \in \mathbb{R}^{M \times 3}$
Next, we use the k-Nearest Neighbour (k-NN) clustering algorithm to search for $k$ neighbours around each downsampled point to cluster and aggregate their features via a mini-PointNet~\cite{qi2017pointnet}, obtaining $M$ local cluster tokens embeddings denoted as $T_P \in \mathbb{R}^{M \times C}$ where $C$ denotes the feature dimension. These tokens encode local spatial geometric regions and interact with long-range features of others in the subsequent transformer layers. 

We implement a hierarchical transformer architecture following~\cite{zhang2022point,zhang2023learning} to encode multi-scale representations, facilitating efficient local-global feature interaction. This design enhances the learning of spatial and semantic structures in 3D point cloud data. \textbf{Point encoder:} For pre-text learning, we apply a high masking ratio (e.g., 80\%) to point cluster tokens, leaving only visible tokens, denoted as $T^v_P \in \mathbb{R}^{M_v \times C}$, where $M_v$ denotes the number of visible tokens. We feed these visible tokens and their respective positional encodings into the point encoder \(f_p(\cdot)\). The output, the encoded visible tokens, are $\text{z}_P = f_p(T^v_P)$. 
We concatenate these with fixed, shared learnable masked tokens $T^m_P$.
\textbf{Point decoder:} Then, we pass these concatenated tokens into a lightweight point decoder \(d_p(\cdot)\), which reconstructs the masked tokens' 3D coordinates by capturing informative spatial cues from visible tokens. 


\textbf{3D-coordinate reconstruction:} Within the decoded cluster tokens $\{T^d_{v}, T^d_m\}$, we use the visible decoded cluster tokens \(T^d_m\) to reconstruct the 3D coordinates of masked tokens and their k-nearest neighbouring points. A single linear projection layer serves as the reconstruction head to predict (reconstruct) the masked points to be compared with the ground-truth 3D coordinates of the masked points $P_m \in \mathbb{R}^{M_m \times k \times 3}$. We compute the reconstruction loss \(\mathcal{L}_{3\text{D}}\) between  \(P_m\) and the corresponding reconstructed 3D points using the Chamfer distance~\cite{fan2017point}. 
\begin{equation}
\footnotesize
\mathcal{L}_{3\text{D}} = \frac{1}{M_m k} 
\text{Chamfer} \left( 
\text{H}_{3\text{D}} \left(T^d_m \right), P_m 
\right)
\end{equation} where \( \text{H}_{3\text{D}}(\cdot) \) denotes the reconstruction head for masked 3D coordinates.

To enhance 3D representation learning, we integrate a 2D pre-trained ViT-B/16~\cite{dosovitskiy2020image} within the depth image branch (Fig.~\ref{fig:architecture}), following~\cite{zhang2023learning}. This enables effective 3D-2D integration by leveraging multi-view depth maps to distil high-level 2D spatial and geometric features from a pre-trained 2D model. 2D semantic-guided masking before point encoder \(f_p(\cdot)\), and 2D-semantic reconstruction after point decoder \(d_p(\cdot)\) facilitate this.

To align point clouds with the 2D model, we project input point cloud $P$ onto three orthogonal planes to generate depth maps  \(\{D_j\}_{j=1}^3\), encoded into multi-view 2D representations. The omitted coordinate is set as the projected pixel value for each point, capturing relative depth relations among points. The remaining two (rounded down) determine the 2D location on the corresponding map. 
The resulting multi-view depth maps enable effective 3D-2D alignment.
We then utilize a 2D pre-trained ViT-B/16, to generate a semantic saliency map 
$\left\{S_j^{2\text{D}}\right\}_{j=1}^{3}$ from the last transformer layer's class token attention weights, as it reveals how much the features contribute to the final classification. The one-view saliency maps indicate the semantic importance of different image regions. 

\textbf{2D semantic-guided masking~\cite{zhang2023learning}:} 
Instead of random masking, we leverage 2D semantic saliency maps to guide the masking of multi-scale point cluster tokens, which sample more semantically significant 3D parts for encoding. We back-project multi-view saliency maps 
into 3D space indexed by the coordinates of cluster tokens $P^T \in \mathbb{R}^{M \times 3}$ and aggregate them as a 3D spatial saliency cloud $S^{3\text{D}} \in \mathbb{R}^{M\times 1}$. The semantic score for each point in \(S^{3\text{D}}\) is the average of its corresponding 2D values from multi-view saliency maps
\(S^{3\text{D}} = \text{Softmax} \left( \frac{1}{3} \sum_{j=1}^{3} \mathrm{proj}(S_j^{2\text{D}}, P^{T}) \right)\).
The softmax function normalizes the \(M\) points within $S^{3D}$ and regards each value as the probability of retaining the corresponding cluster token as visible. 
This 2D semantic prior makes masking into a guided one, prioritizing semantically critical 3D structures, retaining informative spatial geometric cues. 

\textbf{2D-semantic reconstruction~\cite{zhang2023learning}:} We enforce decoded visible cluster tokens $T^d_v$ to reconstruct the extracted multi-view 2D semantics, to transfer 2D pre-trained knowledge into 3D pre-training effectively. We obtain the 2D semantics using the coordinates of visible cluster tokens \(P^T_v \in \mathbb{R}^{M_v \times C}\)
as indices to aggregate corresponding 2D features from \(\{F_j^{2\text{D}}\}_{j=1}^{3}\) 
by view-wise concatenation~\cite{zhang2023learning}. 
\(F_v^{3\text{D}} = \text{Concat} \left\{ \mathrm{proj} \left( F_j^{2\text{D}}, P^T_v \right) \right\}_{j=1}^{3}\), where \(F_v^{3D} \in \mathbb{R}^{M_v \times 3C}\), across multi-view 2D features. 
This process can better integrate multi-view 2D semantics inherited from 2D pre-trained models to enrich the representation of visible 3D tokens. We compute 2D-semantic reconstruction loss \(\mathcal{L}_{2\text{D}}\) between decoded visible cluster tokens \(T^d_v\) and extracted 2D semantics \(F_{v}^{3D}\). 
\begin{equation}
\footnotesize
\mathcal{L}_{2\text{D}} = \frac{1}{M_v} \left\| \text{H}_{2\text{D}}(T_v^\text{d}) - F_v^{3\text{D}} \right\|_2^2
\end{equation}
where 
$\text{H}_{2\text{D}}(\cdot)$ 
is the reconstruction head for visible 2D semantics, similar to $\text{H}_{3\text{D}}(\cdot)$.

\subsection{Pre-trained Image Masked Autoencoding}
\label{sec:mae}

To enhance 3D representation learning, we integrate ImageNet-1K~\cite{deng2009imagenet} pre-trained MAE~\cite{he2022masked} into the RGB image branch (Fig.~\ref{fig:architecture}). This branch consists of a token
embedding, a pre-trained image encoder, and a projection head.

\textbf{Token embedding:} To generate input tokens \(T_R\), we divide each RGB image \(R\) into regular, non-overlapping patches. We select a random small subset of the total image patches (e.g., 25\%)  as visible tokens \(T^v_R\), while the remaining are masked. \textbf{Pre-trained image encoder:} We feed the visible tokens \(T^v_R\) and their corresponding positional encoding into a pre-trained image encoder \(f_i(\cdot)\), generating feature embedding \(\text{z}_R = f_i(T^v_R)\). The encoder extracts high-level semantic and spatial colour features from visible patches of RGB images. \textbf{Projection head:} To establish a 3D-2D correspondence, we introduce a projection head \(g_i(\cdot)\), a lightweight multi-layer perceptron (MLP) that projects the extracted visible patch embeddings from RGB images into a lower-dimensional multi-scale feature space, ensuring compatibility with
multi-scale visible cluster tokens embedding from 3D point cloud. The projected image features are \(h_R = g_i(\text{z}_R)\).

\subsection{Multi-scale Contrastive Learning} 
\label{sec:multiscale}

To establish mutual multi-scale 3D-2D correspondence, we introduce an auxiliary multi-scale
contrastive learning between visible token embeddings from point encoder \(f_p(\cdot)\) and pre-trained image encoder \(f_i(\cdot)\), with a projection head \(g_i(\cdot)\), aligning them in a shared multi-scale feature space. This alignment ensures fine-grained 3D-2D feature consistency across different scales, yielding a better 3D representation learning capability.


\textbf{Multi-scale 3D-2D correspondence:}
The point encoder \(f_p(\cdot)\) extracts hierarchical embeddings \(\text{z}^s_P\) of visible cluster tokens from point cloud \(P\) at three scales: \(\text{z}^1_P\) (\emph{first-scale}), \(\text{z}^2_P\) (\emph{second-scale}), \(\text{z}^3_P\) (\emph{third-scale}). Similarly, the pre-trained image encoder \(f_i(\cdot)\), extracts feature embedding of visible patches $\text{z}_R$ from corresponding RGB image \(R\), capturing high-level visual semantics. The projection head \(g_i(\cdot)\) maps these into the multi-scale feature space: $h^s_R = g^s_i(\text{z}_i)$ into the multi-scale hierarchical visible cluster tokens embedding space from point cloud \(P\): \(h^1_R\) (\emph{first-scale}), \(h^2_R\) (\emph{second-scale}), \(h^3_R\) (\emph{third-scale}) ensuring alignment with 3D point cloud multi-scale features.

\textbf{Multi-scale contrastive loss:}
To maximize mutual multi-scale 3D-2D correspondence of visible token embeddings from point clouds and RGB images, we formulate a contrastive loss leveraging the NT-Xent loss proposed in SimCLR~\cite{chen2020simple}. This loss function ensures that matching features of visible token embeddings at different scales are pulled closer in the shared multi-scale feature space while unrelated ones are pushed apart, reinforcing fine-grained 3D-2D alignment. We apply NT-Xent loss at each scale level and average (suppl. carries details). 
\begin{equation} \footnotesize
\mathcal{L}_C = \frac{1}{2N} \left(\text{NT-Xent}\left(\text{z}^s_P, h^s_R\right) + \text{NT-Xent}\left(\text{h}^s_R, z^s_P\right)\right)
\end{equation}
%
%
%
where \(s\) refers to each of the three scales. This approach facilitates the correspondence between complementary 3D and 2D features, fostering more discriminative and transferable multi-modal representations.


Finally, we obtain the resultant pre-training loss function for RNDP-MAE as the combination of reconstruction losses of point cloud branch: \(\mathcal{L}_{3\text{D}}\), \(\mathcal{L}_{2\text{D}}\), and contrastive loss \(\mathcal{L}_C\), where 2D semantic-guided masking with \(\mathcal{L}_{2\text{D}}\) and \(\mathcal{L}_C\) encourage the model to capture geometric and colour features.
%
\(\mathcal{L} = \mathcal{L}_{3\text{D}} + \mathcal{L}_{2\text{D}} + \lambda_C \times \mathcal{L}_C\)
where 
weight $\lambda_C$ balances the contributions of contrastive learning with other losses. This framework enables effective 3D-2D alignment, making the point encoder transferable for downstream tasks. After pre-training, we just used the point encoder and discarded the RGB image branch during fine-tuning/linear evaluation.


\section{Experiments}
\label{sec:experiments}

In this section, we report our extensive experiments to evaluate RNDP-MAE: First, we pre-train the model on the ShapeNet~\cite{chang2015shapenet} and ShapeNetRendering~\cite{xu2019disn} training sets. Next, we 
report linear object classification performance without full fine-tuning. We then present the full fine-tuning results of RNDP-MAE on various 3D downstream tasks, including object classification and part segmentation. Finally, we perform comprehensive ablation studies to analyze the effect of the components in the loss function, each major component---point cloud, RGB images, and depth images---in our model, and the number of scales.

\subsection{Results on Downstream Tasks}
\label{sec:results}

We evaluate the transferability of RNDP-MAE on widely used 3D object classification and part segmentation benchmarks:
ModelNet40~\cite{wu20153d}, ScanObjectNN~\cite{uy2019revisiting} and ShapeNetPart~\cite{yi2016scalable}. (\textit{See supplementary for detailed descriptions of datasets and implementation details.})

\textbf{3D Object Classification.} To demonstrate our approach's generalizability in both synthetic and real-world, we perform 3D object classification (Linear SVM and Full fine-tuning) experiments on two benchmark datasets: ModelNet40 and ScanObjectNN.

\textbf{Linear SVM.} Tab.~\ref{tab:linear_svm} reports linear object classification results and accuracy improvement, with RNDP-MAE achieving 93.9\% on ModelNet40 and 89.2\% on ScanObjectNN, surpassing previous state-of-the-art methods. We perform experiments with Point-M2AE and I2P-MAE backbones and RNDP-MAE consistently achieves superior performance compared to corresponding prior self-supervised approaches~\cite{zhang2022point,zhang2022pointclip} across both backbones, showing that our proposed joint learning objective generalizes to out-of-distribution (OOD) data as well, thus establishing a new benchmark in self-supervised 3D representation learning. Notably, RNDP-MAE surpasses second-best I2P-MAE by 0.5\% on ModelNet40 and 2.1\% on ScanObjectNN, demonstrating superior feature learning and generalization to OOD data.

\begin{table}[h!]
\vspace{-2.5pt}
\centering
\footnotesize
\resizebox{0.85\linewidth}{!}{%
\begin{tabular}{@{}lcr@{}}
\toprule
\textbf{Method} & \textbf{ModelNet40} & \textbf{ScanObjectNN} \\
\midrule
3D-GAN~\cite{wu2016learning} & 83.3 & - \\
Latent-GAN\(^{*}\)~\cite{valsesia2020learning} & 85.7 & - \\
SO-Net~\cite{li2018so} & 87.3 & - \\
FoldingNet\(^{*}\)~\cite{yang2018foldingnet} & 88.4 & - \\
VIP-GAN~\cite{han2019view} & 90.2 & - \\
\midrule
Jigsaw3D\(^{*}\)~\cite{sauder2019self} (PointNet/DGCNN) & 87.3/90.6 & 55.2/59.5 \\
OcCo~\cite{wang2021unsupervised} (PointNet/DGCNN) & 88.7/89.2 & 69.5/78.3 \\
STRL\(^{*}\)~\cite{huang2021spatio} (PointNet/DGCNN) & 88.3/90.9 & 74.2/77.9 \\
CrossPoint\(^{*}\)~\cite{afham2022crosspoint}
(PointNet/DGCNN) & 89.1/91.2 & 75.6/81.7 \\
\midrule
Transformer + OcCo~\cite{yu2022point} & 89.6 & - \\
Point-BERT\(^{*}\)~\cite{yu2022point} & 87.4 & - \\
Point-MAE\(^{*}\)~\cite{pang2022masked}& 91.0 & 77.7 \\
Point-M2AE\(^{*}\)~\cite{zhang2022point} & 92.9 & 84.1 \\
\textbf{RNDP-MAE}\(^{*}\) (Point-M2AE) & \textcolor{blue}{93.4} & 85.9 \\
\midrule
I2P-MAE\(^{*}\)~\cite{zhang2023learning} & \textcolor{blue}{93.4} & \textcolor{blue}{87.1} \\
\rowcolor{pink!10}
\textbf{RNDP-MAE}\(^{*}\) (I2P-MAE) & \textcolor{red}{93.9} & \textcolor{red}{89.2} \\
\textit{Improvement} & \textcolor{gray}{+0.5} & \textcolor{gray}{+2.1} \\
\bottomrule
\end{tabular}%
}
\vspace{-5pt}
\captionsetup{font=footnotesize}
\caption{\textbf{Comparison of ModelNet40~\cite{wu20153d} and ScanObjectNN~\cite{uy2019revisiting} linear SVM classification results (\%) with state-of-the-art self-supervised methods.} A linear SVM classifier is fitted onto the training split using the pre-trained point encoder and overall classification accuracy in the test split is reported. The best and second best results are highlighted in \textcolor{red}{red} and \textcolor{blue}{blue}. RNDP-MAE surpasses existing works in both Point-M2AE and I2P-MAE backbone, demonstrating effectiveness in both synthetic and real-world settings. We adopt the OBJ-BG split for ScanObjectNN following ~\cite{afham2022crosspoint}. \(^{*}\)Indicates that the model is pre-trained on ShapeNet~\cite{chang2015shapenet}.
}
\label{tab:linear_svm}
\vspace{-7.5pt}
\end{table}

\textbf{Full Fine-tuning.} Even without full fine-tuning, RNDP-MAE already achieved linear SVM results 93.9\% on ModelNet40 and 89.2\% on ScanObjecNN, surpassing most prior works and demonstrating strong transferability. After pre-training, we fully fine-tune the pre-trained point encoder for 3D object classification (real-world and synthetic), and part segmentation. We do not use the voting strategy except ModelNet40 for evaluation.
Tab.~\ref{table:modelnet40} reports the classification performance of existing methods before and after the voting on ModelNet40.
RNDP-MAE achieves state-of-the-art performance for both settings, With only a 1k input point number, 
further improved from Linear SVM accuracy by +0.2\% after fine-tuning, and reaching 94.1\% with offline voting. Similarly, Tab.~\ref{table:scanobjectnn}, reports RNDP-MAE consistently outperforms other self-supervised baselines, surpassing the second-best I2P-MAE by +0.13\%, +0.73\%, and +1.13\% respectively across the three ScanObjectNN splits. 

\begin{table}[h!]
\vspace{-2.5pt}
\centering
\footnotesize
\resizebox{0.7\linewidth}{!}{%
\begin{tabular}{@{}lccr@{}}
\toprule
\textbf{Method} & \textbf{\#points} & No Voting & Voting \\
\midrule
PointNet~\cite{qi2017pointnet} & 1k & 89.2 & - \\
PointNet++~\cite{qi2017pointnet++} & 1k & 90.7 & - \\
PointCNN~\cite{li2018pointcnn} & 1k & 92.2 & - \\
DGCNN~\cite{wang2019dynamic} & 1k & 92.9 & 93.6 \\
PCT~\cite{guo2021pct} & 1k & 93.2 & - \\
Point Transformer~\cite{zhao2021point} & - & 93.7 & - \\
\midrule
Transformer~\cite{yu2022point} & 1k & 91.4 \\
Point-BERT\(^\dagger\)~\cite{yu2022point} & 1k & 92.7 & 93.2 \\
Point-BERT & 4k & 92.9 & 93.4 \\
Point-BERT & 8k & 93.2 & 93.8 \\
MAE3D\(^\dagger\)~\cite{jiang2023masked} & 1k & - & 93.4 \\
MaskPoint\(^\dagger\)~\cite{liu2022masked} & 1k & - & 93.8 \\
Point-MAE\(^\dagger\)~\cite{pang2022masked} & 1k & 93.2 & 93.8 \\
\textcolor{gray}{Point-MAE} & \textcolor{gray}{8k} & - & \textcolor{gray}{94.0} \\
Point-M2AE\(^\dagger\)~\cite{zhang2022point} & 1k & 93.4 & 94.0 \\
I2P-MAE\(^\dagger\)~\cite{zhang2023learning} & 1k & \textcolor{blue}{93.7} & \textcolor{blue}{94.1} \\
\midrule
\rowcolor{pink!20}
\textbf{RNDP-MAE\(^\dagger\)} & \textbf{1k} & \textcolor{red}{94.1} & \textcolor{red}{94.3} \\
\bottomrule
\end{tabular}%
}
\vspace{-5pt}
\captionsetup{font=footnotesize}
\caption{\textbf{Synthetic 3D object classification on ModelNet40}. We report the results (\%) before and after the voting. \#points and \(^\dagger\) denotes the number of points for training and full fine-tuning encoder after self-supervised pre-training. 
}
\label{table:modelnet40}
\vspace{-7.5pt}
\end{table}

\begin{table}[h!]
\vspace{-2.5pt}
\centering
\footnotesize
\resizebox{0.75\linewidth}{!}{%
\begin{tabular}{@{}lccr@{}}
\toprule
\textbf{Method} & \textbf{OBJ-BG} & \textbf{OBJ-ONLY} & \textbf{PB-T50-RS} \\ 
\midrule
PointNet~\cite{qi2017pointnet} & 73.3 & 79.2 & 68.0 \\
PointNet++~\cite{qi2017pointnet++} & 82.3 & 84.3 & 77.9 \\
DGCNN~\cite{wang2019dynamic} & 82.8 & 86.2 & 78.1 \\
PointCNN~\cite{li2018pointcnn} & 86.1 & 85.5 & 78.5 \\
\midrule
Transformer~\cite{yu2022point} & 79.86 & 80.55 & 77.24 \\
Point-BERT\(^\dagger\)~\cite{yu2022point} & 87.43 & 88.12 & 83.07 \\
Point-MAE\(^\dagger\)~\cite{pang2022masked} & 90.02 & 88.29 & 85.18 \\
Point-M2AE\(^\dagger\)~\cite{zhang2022point} & 91.22 & 88.81 & 86.43 \\
I2P-MAE\(^\dagger\)~\cite{zhang2023learning} & \textcolor{blue}{94.15} & \textcolor{blue}{91.57} & \textcolor{blue}{90.11} \\
\midrule
\rowcolor{pink!20}
\textbf{RNDP-MAE}\(^\dagger\) & \textcolor{red}{94.28} & \textcolor{red}{92.3} & \textcolor{red}{91.24} \\
\textit{Improvement} & \textcolor{gray}{+0.13} & \textcolor{gray}{+0.73} & \textcolor{gray}{+1.13} \\
\bottomrule
\end{tabular}%
}
\vspace{-5pt}
\captionsetup{font=footnotesize}
\caption{\textbf{Real-world 3D object classification on ScanObjectNN}. We report the results (\%) on the three splits of ScanObjectNN. \(^\dagger\)denotes fine-tuning the encoder after self-supervised pre-training. 
}
\label{table:scanobjectnn}
\vspace{-10pt}
\end{table}

\textbf{Part Segmentation.} For a fair comparison with prior works, we adopt the Point-M2AE backbone as a default for the point cloud branch, as the I2P-MAE paper authors haven't released evaluation code for the part segmentation. We use the same simple segmentation head, which performs straightforward upsampling point tokens at 3-scales [64, 256, 384] points across different stages. This validates the efficacy of RNDP-MAE in capturing both high-level visual semantics and fine-grained geometric attributes. These upsampled tokens are then concatenated along the feature dimension to generate the final output.

\begin{table}[h!]
\vspace{-2.5pt}
\centering
\footnotesize
\resizebox{0.7\linewidth}{!}{%
\begin{tabular}{@{}lcr@{}}
\toprule
\textbf{Method} & \textbf{mIoU\(_C\) (\%)} & \textbf{mIoU\(_I\) (\%)} \\
\midrule
PointNet~\cite{qi2017pointnet} & 80.39 & 83.70 \\
PointNet++~\cite{qi2017pointnet++} & 81.85 & 85.10 \\
DGCNN~\cite{zhao2021graph} & 82.33 & 85.20 \\
PointMLP~\cite{yu2022point} & 84.60 & 86.10 \\
\midrule
Transformer~\cite{yu2022point} & 83.42 & 85.10 \\
Transformer + OcCo\(^\dagger\)~\cite{yu2022point} & 83.42 & 85.10 \\
MaskPoint\(^\dagger\)~\cite{liu2022masked} & 84.40 & 86.60 \\
Point-MAE\(^\dagger\)~\cite{pang2022masked} & - & 86.10 \\
Point-M2AE\(^\dagger\)~\cite{zhang2022point} & 84.86 & 86.51 \\
I2P-MAE\(^\dagger\)~\cite{zhang2023learning} & \textcolor{blue}{85.15} & \textcolor{blue}{86.76} \\
\midrule
\rowcolor{pink!20}
\textbf{RNDP-MAE}\(^\dagger\) (Point-M2AE) & \textcolor{red}{85.29} & \textcolor{red}{86.82} \\
\textit{Improvement} & \textcolor{gray}{+0.14} & \textcolor{gray}{+0.06} \\
\bottomrule
\end{tabular}%
}
\vspace{-5pt}
\captionsetup{font=footnotesize}
\caption{\textbf{Part segmentation results on ShapeNetPart dataset.} We report
the \emph{mean intersection-over-union} (mIoU) metric for part categories mIoU\(_C\) and instances mIoU\(_I\) (\%) in the dataset. 
across all the object classes. \(^\dagger\)denotes fine-tuning the encoder after self-supervised pre-training.}
\label{tab:part_segmentation}
\vspace{-10pt}
\end{table}

\subsection{Ablation Studies and Analysis}

As ablations, we present an analysis of the effect of components in the loss function, each major component---point cloud, RGB images, and depth images---in our model, and the number of scales.
All our experiments follow \S~\ref{sec:results} with default pre-trained point encoder I2P-MAE and classifying with linear SVM on the test set unless stated otherwise. 


\noindent\textbf{Impact of the learning objective:} As described in \S~\ref{sec:method}, our approach 
integrates 2D semantic-guided masking and multi-scale contrastive learning to pre-train the point encoder. We hypothesize that addressing both objectives together contributes to a better 3D representation learning compared to using either objective individually. 2D semantic-guided masking leverages a 2D pre-trained model to 
capture fine-grained part semantics, ensuring 
masked regions in the 3D point cloud are semantically meaningful. Meanwhile, multi-scale contrastive learning establishes hard positive samples to make the learning  more challenging, thus yielding better results. We empirically test this hypothesis by pre-training the point encoder in all possible settings and evaluating with a linear SVM classifier on ModelNet40. Tab.~\ref{tab:impact} report the result in all the learning settings, the proposed joint learning paradigm performs better than the individual objectives. In particular, joint 2D-guided masking and multi-scale contrastive learning objectives obtain accuracy gains of 0.5\% over the second-best approach in ModelNet40 with default I2P-MAE backbone. We observe that linear SVM evaluation with multi-scale contrastive learning marginally surpasses (0.03\%) that with 2D-guided masking in linear object classification accuracy. We believe that the multi-scale contrastive learning objective facilitates a part semantic understanding, by visible token feature embeddings from the point clouds and RGB images close together in the multi-scale feature space.

\begin{table}[h!]
\vspace{-5pt}
\centering
\begin{minipage}[t]{.475\linewidth}
\resizebox{\linewidth}{!}{%
\begin{tabular}[t]{@{}lcr@{}}
\toprule
\textbf{2D-guided} & \multirow{2}{*}{\(\mathcal{L}_\text{C}\)} & \textbf{Linear SVM} \\
\textbf{masking} + \(\mathcal{L}_{2\text{D}}\) & & \((\%)\) \\
\midrule
\ding{55} & \ding{55} & 92.87 \\
\ding{55} & \checkmark & 93.38 \\
\checkmark & \ding{55} & 93.35 \\
\rowcolor{pink!20}
\checkmark & \checkmark & \textbf{93.89} \\
\bottomrule
\end{tabular}%
}
\label{tab:impact}
\end{minipage}%
\quad
\begin{minipage}[t]{0.475\linewidth}
\footnotesize
\resizebox{\linewidth}{!}{%
\begin{tabular}[t]{@{}lr@{}}
\toprule
\textbf{Category} & \textbf{ModelNet40} \\
\midrule
Point & 92.9 \\
Depth + Point & 93.4 \\
RGB + Point & 93.4 \\
\rowcolor{pink!20}
\textbf{RGB-Depth + Point} & \textbf{93.9} \\
\bottomrule
\end{tabular}%
}
\end{minipage}
\vspace{-5pt}
\captionsetup{font=footnotesize}
\caption{\textbf{Contributions of individual components} (2D-guided masking + \(\mathcal{L}_{2\text{D}}\) + \(\mathcal{L}_{\text{C}}\)) \textbf{and 2D image modalities.}
Classification results with Linear SVM on the pre-trained embedding on ModelNet40, demonstrate that the proposed joint learning paradigm performs better than the individual objectives. Linear SVM classification results (\%) of RGB image with colour and depth image with geometry}
\label{tab:impact}
\vspace{-7.5pt}
\end{table}

\begin{figure}[t!]
\centering
\scriptsize
\includegraphics[width=\linewidth]{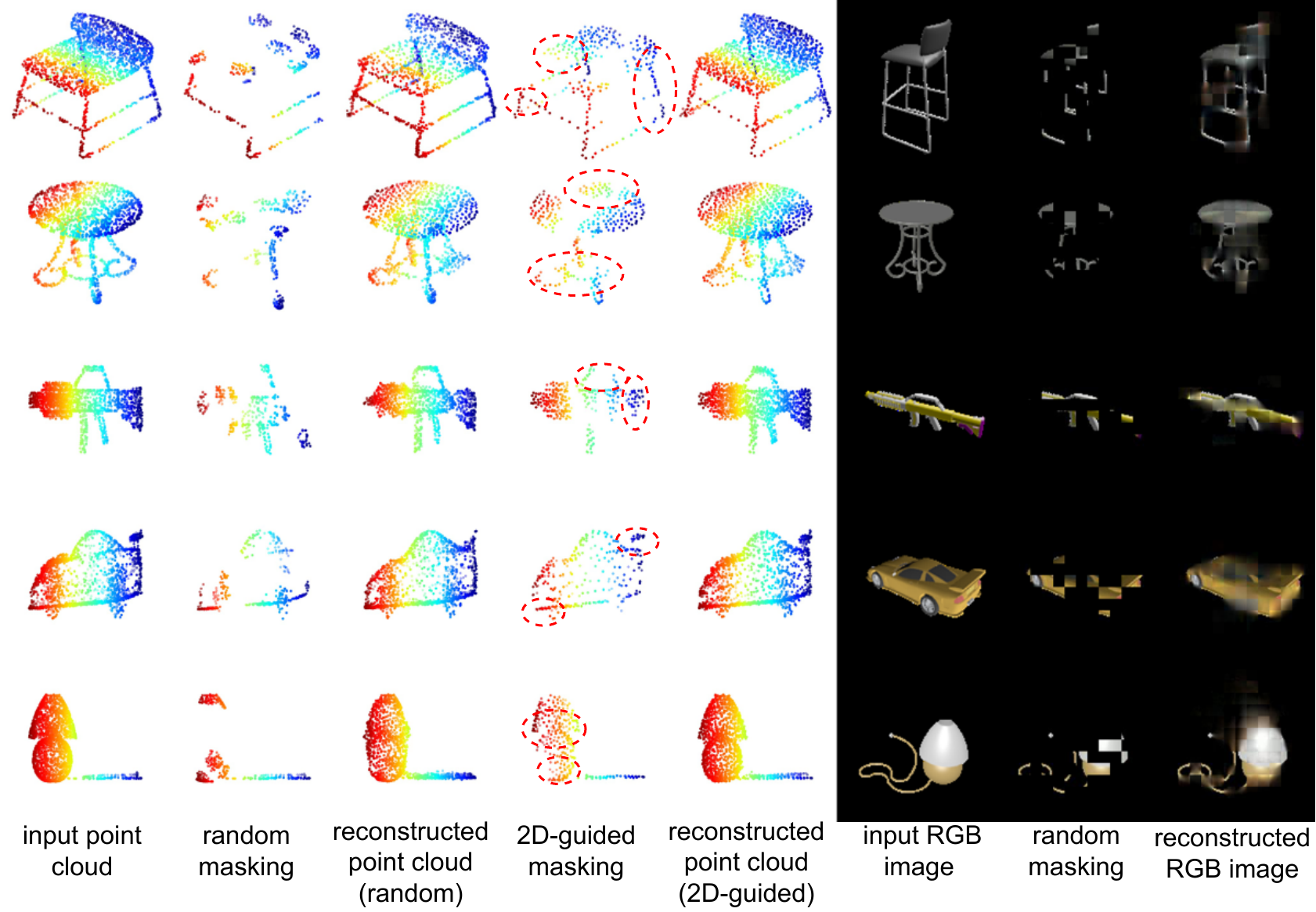}
\vspace{-15pt}
\captionsetup{font=footnotesize}
\caption{\textbf{Reconstruction visualization of point clouds and corresponding RGB images.} Our RNDP-MAE can reconstruct point clouds with 80\% random masking and 2D-guided masking (first 5 columns) and applies 75\% random masking to RGB images and
leverage the ImageNet-1K~\cite{deng2009imagenet} pre-trained MAE decoder to see how well it reconstructs RGB images 
(6th column onward). The masking guided by learned 2D semantic knowledge from depth data (4th column), preserves more semantically important 3D structures than random masking (2nd column). Notably, 2D-guided masking marked with dotted circles, emphasizes geometric structural areas for better reconstruction (5th column) than random reconstructions (3rd column).}
\label{fig:visualization}
\vspace{-10pt}
\end{figure}

\textbf{Category of 2D images:} To further analyze the contribution of the two types of images, we set the rendered \(P\) as an RGB image and projected \(P\) as a depth image. Following the strategy of correlated features, the results obtained are in Tab.~\ref{tab:impact}. The performance is slightly reduced when a single image modality is used as an auxiliary. The linear SVM classification accuracy using RGB images is 93.38\% compared to 93.35\% for depth data. 
This shows that using RGB images is better than depth data. The colour distinctions in the local structure of the image (e.g., fuselage, frame, grip see Fig.~\ref{fig:visualization}) are more likely to facilitate the part semantic understanding of the corresponding point cloud.
More importantly, since the initial channels contain different information, combining the features of the two classes of images
can provide more discriminative representations for 3D point clouds


\textbf{Multi-scale contrastive learning:} 
We conduct an ablation study to evaluate the impact of multi-scale contrastive learning on part segmentation. Tab.~\ref{tab:multiscale} presents the \emph{mean intersection-over-union} (mIoU) for part categories mIoU\(_C\) and instances mIoU\(_I\) on ShapeNetPart at different scale configurations. Our default three-scale contrastive learning model \((s=3)\) achieves the highest performance, demonstrating its efficacy in capturing fine-grained hierarchical feature correspondence across scales.

\begin{table}[h!]
\vspace{-5pt}
\centering
\footnotesize
\resizebox{0.55\linewidth}{!}{%
\begin{tabular}{@{}lcr@{}}
\toprule
\textbf{Multi-scale (s)} & \textbf{mIoU\(_C\) (\%)} & \textbf{mIoU\(_I\) (\%)} \\
\midrule
\(s=1\) [64] & 84.90 & 86.64 \\
\(s=2\) [64, 256] & 85.07 & 86.70 \\
\rowcolor{pink!20}
\(s=3\) [64, 256, 512] & 85.29 & 86.82 \\
\bottomrule
\end{tabular}%
}
\vspace{-5pt}
\captionsetup{font=footnotesize}
\caption{\textbf{Impact of Multi-Scale Contrastive Learning on Part Segmentation.} Increasing the number of scales improves segmentation accuracy by capturing hierarchical spatial relationships in 3D data, as shown by higher mIoU scores for both part categories and instances.}
\label{tab:multiscale}
\vspace{-7.5pt}
\end{table}



\textbf{Qualitative results:}
We visualize the input point cloud, random masking, reconstructed 3D coordinates (random), 2D-guided masking, and reconstructed 3D coordinates (2D-guided). Additionally, we present corresponding input RGB images, random masking and imageNet-1K~\cite{deng2009imagenet} pre-trained decoder reconstructed RGB image (Fig.~\ref{fig:visualization}. Point cloud masking guided by learned 2D semantics from pre-trained model (higher attention clusters) retain
key structural regions of the 3D shapes (e.g., the frame of a chair, the top grip of a riffle, the structure of a car, and edges of a lamp). The integration of RGB-D data complements this process, capturing both colour and geometric features. This 2D-3D correlation improves the reconstruction quality and facilitates transferable 3D representation learning
through cross-modal feature alignment.

\section{Conclusion}
\label{sec:conclusion}

This paper proposes RNDP-MAE, a self-supervised MAE pre-training framework integrating point clouds with RGB-D image data. The learned complementary colour and geometric features are crucial for distinguishing semantically similar objects but different, such as wooden and steel chairs, which share structural similarities but differ in material properties. Furthermore, we demonstrate how 2D-guided masking and semantic reconstruction enable capturing geometric features while hierarchical multi-scale contrastive learning establishes 3D-2D correspondence while effectively distilling colour features. These novel contributions enable our architecture to outperform existing methods both quantitatively and qualitatively. We hope that this paper's contributions will significantly impact the 3D vision research community.

\textbf{Acknowledgments} The authors would like to thank Chamuditha Jayanga (QUT, Australia) for his valuable comments and suggestions on the manuscript. The computational resources for this research were supported by the Accelerating Higher Education Expansion and Development (AHEAD) Operation Grant No. 6026-LK/8743-LK from the Ministry of Higher Education, Sri Lanka, funded by the World Bank and the National Research Council of Sri Lanka Grant No. 19-080.

{
    \small
    \bibliographystyle{ieeenat_fullname}
    \bibliography{main}
}

\clearpage
\maketitlesupplementary

\setcounter{section}{0}
\setcounter{figure}{0}   
\setcounter{table}{0}  

\noindent The supplementary material presented in this paper provides an in-depth analysis of the proposed method. We elaborate on more details of RNDP-MAE as follows:
\begin{itemize}
\item Overall framework details (\S~\ref{sec:framework})
\item Implementation details with dataset descriptions (\S~\ref{sec:implementation})
\item Further ablation studies and analysis (\S~\ref{sec:further})
\item Qualitative visualization results of reconstructed point clouds and RGB images on selected samples. (\S~\ref{sec:qualitative})
\end{itemize}

\section{Framework Details}
\label{sec:framework}

Evaluating 3D representation quality remains challenging due to the sparse, irregular and unordered nature of point clouds. Traditional methods transform them into 3D colour and geometric projections for joint evaluation~\cite{tao2021point}. However, these methods often struggle with self-supervised pre-training as they fail to capture either colour or geometric information while handling the complexity of contrastive learning in 3D. To address these limitations, we integrate point clouds with corresponding 2D RGB-D images to enrich colour and geometric features for effective implementation. 

\textbf{Pre-training Backbone.} Following recent works in MAEs~\cite{zhang2022point,zhang2023learning}, we pre-train a framework that supports 2D semantic-guided point cloud masking with 2D semantic reconstruction and multi-scale contrastive learning. For the RGB image branch, we utilize an ImageNet-1K~\cite{deng2009imagenet} pre-trained MAE, avoiding the computational overhead of training two separate encoders. We designed a three-tower structure as illustrated in Fig.~\ref{fig:architecture}. The whole framework is divided into
three branches consisting of a point cloud branch, an RGB image branch, and a depth image branch.

\textbf{Point encoder:} We adopt I2P-MAE (with CLIP ViT-B/16 to process depth maps) or Point-M2AE encoder (80\%), which effectively extracts 3D representations. \textbf{Pre-trained image encoder:} An ImageNet-1K~\cite{deng2009imagenet} pre-trained MAE encoder (75\%) ViT-B/16 extracts 2D features, providing decent spatial priors learned from RGB images, easing the learning of each spatial locations in point clouds, and distilling learned colour knowledge RGB images into the corresponding point cloud representation.

The RNDP-MAE encoder and decoder architectures follow the standard ViT-based~\cite{dosovitskiy2020image} transformer design consisting of several blocks. Tab.~\ref{tab:encoder-decoder} outlines our framework's encoder and decoder architecture, integrating point cloud, depth image, and RGB image branches for all experiments. We adopt an asymmetric hierarchical transformer-based encoder-decoder, 2D pre-trained ViT-B/16, and pre-trained MAE-based image encoder framework that integrates point cloud, depth image, and RGB image branches for all experiments. We use an asymmetric hierarchical encoder-decoder framework
for self-supervised 3D pre-training and discarding the decoder during liner SVM classification, full fine-tuning, and part segmentation.

\begin{table*}[t!]
\centering
\resizebox{\linewidth}{!}{
\begin{tabular}[t]{@{}l|cccc|ccr@{}}
\toprule
\textbf{Stage} & \multicolumn{4}{c|}{\textbf{RNDP-MAE Configuration}} & \multicolumn{3}{c}{\textbf{Output Sizes}} \\
\cline{2-8}
& \multicolumn{2}{c}{\textbf{Point Cloud Branch}} & \textbf{Depth Image Branch} & \textbf{RGB Image Branch} & \textbf{Point Cloud} & \textbf{Depth Image} & \textbf{RGB Image} \\
& \textbf{Point-M2AE~\cite{zhang2022point}} & \textbf{I2P-MAE~\cite{zhang2023learning}} & \textbf{CLIP~\cite{radford2021learning} Pre-trained ViT-B/16~\cite{dosovitskiy2020image}} & \textbf{Pre-trained MAE~\cite{he2022masked} ViT-B/16} & \emph{(consider first-scale)} & \\
\midrule
input data & \multicolumn{2}{c}{point cloud $\left(P\right)$} & \begin{tabular}[c]{c} multi-view depth \\ maps $\left( \{D_j\}_{j=1}^3 \right)$ \end{tabular} & RGB image $\left(R\right)$ & $2048 \times 3$ & $3 \times 224 \times 224$ & $3 \times 224 \times 224$ \\
batch size & \multicolumn{2}{c}{64} & 64 & 64 & $64 \times 2048 \times 3$ & $64 \times 3 \times 224 \times 224$ & $64 \times 3 \times 224 \times 224$ \\
token embed & \multicolumn{2}{c}{group sizes: [8, 8, 16],} & \multirow{2}{*}{Patch Size: $3 \times 16 \times 16$} & \multirow{2}{*}{Patch Size: $3 \times 16 \times 16$} & total clusters: $64 \times 64$ & total patches: $64 \times 14 \times 14$ & total patches: $64 \times 14 \times 14$ \\
& \multicolumn{2}{c}{num groups: [64, 256, 512]} & & & token embed $64 \times 64 \times 96$ & feature map $64 \times 14 \times 14 \times 512$ & token embed $64 \times 14 \times 14 \times 768$ \\
masking & multi-scale random & multi-scale 2D- & \multirow{2}{*}{\ding{55}} & random & \multirow{2}{*}{\begin{tabular}[c]{c} $64 \times \left[ 64 \times (1 - \rho) \times 96\right] =$ \\ $64 \times 13$ \end{tabular}} & \ding{55} & \multirow{2}{*}{\begin{tabular}[c]{c} $64 \times \left[14 \times 14 \times (1 - \rho) \times 768\right] =$ \\ $64 \times 50$ \end{tabular}} \\

& masking (80\%) & guided masking (80\%) & & masking (75\%) & & \\

encoder & \multicolumn{2}{c}{$\left[\begin{array}{c} \text{encoder depths:}~[5,~5,~5], \\ \text{encoder dims.:}~[96,~384,~192], \\ \text{local radius:}~[0,~0,~0]~\# \text{disabled} \end{array} \right]$} & $\left[\begin{array}{c} \text{ViT-B/16} \\ \text{encoder dim:}~[MHA~(512)] \end{array} \right]$ & $\left[\begin{array}{c} \text{ViT-B/16} \\ \text{encoder depth:}~3, \\ \text{encoder dim:}~[MHA~(768)] \end{array} \right]$ & \begin{tabular}[c]{c} $64 \times [64 \times (1 - \rho)] \times 96 =$ \\ $64 \times 13 \times 96$ \end{tabular} & \ding{55} & \begin{tabular}[c]{c} $64 \times [14 \times 14 \times (1 - \rho)] \times 768 =$ \\ $64 \times 50 \times 768$ \end{tabular} \\
projection head & \multicolumn{2}{c}{\ding{55},} & \multirow{2}{*}{\ding{55}} & 768 $\to$ 96, & $64 \times 13 \times 96$ & \ding{55} & $64 \times 50 \times 96$ \\
(MLP) & \multicolumn{2}{c}{.mean(dim=1)} & & .mean(dim=1) & $64 \times 96$ & \ding{55} & $64 \times 96$ \\
3D-2D & \multicolumn{2}{c}{multi-scale contrastive Learning +} & spatial saliency & projection head & \multirow{2}{*}{$64 \times 96$} & \multirow{2}{*}{\ding{55}} & \multirow{2}{*}{$64 \times 96$} \\
correspondence & \ding{55} & 2D-guided masking & cloud & (MLP) & & \\
projection & \multicolumn{2}{c}{$\left[\begin{array}{c} \text{embedding dim:}~[384,~192], \\ \textit{concat learnable masked tokens} \end{array} \right]$} & \ding{55} & \ding{55} & $64 \times 64 \times 384$ & \ding{55} & \ding{55} \\
decoder & \multicolumn{2}{c}{$\left[\begin{array}{c} \text{decoder depths:}~[1,~1], \\ \text{decoder dims.:}~[384,~192], \\ \text{decoder up blocks:}~[1,~1] \end{array} \right]$} & \ding{55} & \ding{55} & $64 \times [64 \times (1 - \rho)] \times 384$ & \ding{55} & \ding{55} \\
reconstruction & 3D coordinate & 3D coordinate + 2D & \multirow{2}{*}{\ding{55}} & \multirow{2}{*}{\ding{55}} & $64 \times [2048 \times 3]$ & \multirow{2}{*}{\ding{55}} & \multirow{2}{*}{\ding{55}} \\
targets & reconstruction & semantic reconstruction & & & $2048 \times 3$ & \\
\bottomrule
\end{tabular}%
}
\caption{\textbf{Encoder and decoder architectural details of RNDP-MAE}. We implement a hierarchical \emph{multi-scale} transformer for both point encoder backbone, with a Depth image branch leveraging pre-trained ViT-B/16 and an RGB image branch leveraging pre-trained ViT-B/16 MAE encoder. \(MHA\) denotes multi-head self-attention.
The output sizes are denoted as 
$\left[B \times N \times D\right]$ for batch size, number of visible tokens, and embedding dimension.}
\label{tab:encoder-decoder}
\end{table*}

These encoder's visible token embeddings facilitates 3D-2D feature correspondence by maximizing mutual information between point clouds and RGB images in a self-supervised manner. Furthermore, this process effectively distils learned colour and geometric knowledge from RGB-D images to point clouds using 2D-guided masking with 2D semantic reconstruction and multi-scale contrastive learning. This joint objective enables the model’s ability to effectively capture visual concepts and extract semantic attributes, akin to human 3D perception.















\noindent \(\text{NT-Xent}(\text{z}^s_P, h^s_R)\) loss formulation.

\begin{equation*}
\begin{multlined}[b] \text{NT-Xent}(i, \text{z}^s_P, h^s_R) = \frac{1}{3N} \sum\limits_{s=1}^{3} - \log \\ \frac{\exp(\text{sim}(\text{z}^s_{P_i}, h^s_{R_i}) / \tau)}{\sum \limits_{\substack{k=1 \\ k \neq i}}^{N} \exp(\text{sim}(\text{z}^s_{P_i}, \text{z}^s_{P_k}) / \tau) + \sum \limits_{\substack{k=1}}^{N} \exp(\text{sim}(\text{z}^s_{P_i}, h^s_{R_k}) / \tau)} \end{multlined}
\end{equation*}

\section{Implementation Details}
\label{sec:implementation}

We will release our code + visualization code, pre-trained models and reconstruction visualization for selected samples, along with the specific pre-training configurations on GitHub upon acceptance. We followed previous MAE-based pre-training configurations from~\cite{he2022masked,zhang2022point,zhang2023learning} that worked
well for our models.

\textbf{Datasets.} We pre-train RNDP-MAE on the ShapeNet~\cite{chang2015shapenet} expanded dataset, which originally contained over 50,000 synthetic CAD models across 55 object categories. The corresponding rendered RGB images are obtained from ShapeNetRendering~\cite{xu2019disn} the ShapeNet point clouds corresponding rendered 16 RGB images obtained from different random camera viewpoints, which has 43,420 images from 13 object categories. After pre-training, we conduct experiments with a pre-trained point encoder on ModelNet40~\cite{wu20153d}, ScanObjectNN~\cite{uy2019revisiting}, and ShapeNetPart~\cite{yi2016scalable} datasets.
\textbf{Preprocessing.} For each point cloud, we randomly select an RGB image from all the rendered images available, which is captured from a random arbitrary viewpoint. To generate multi-view depth maps, the point cloud is projected from three orthogonal views and obtains the feature size \(H\times W\) of \(14 \times 14\). We use 2048 points for each point cloud while the corresponding RGB image and depth maps are resized to \(3 \times224 \times 224\) and we use a patch size of 16 to patchify images. 

\textbf{Implementation Details.} For a fair comparison, we closely follow the same MAE transformer framework used in Point-M2AE~\cite{pang2022masked} and I2P-MAE~\cite{zhang2023learning} for the point cloud branch. The point encoder consists of a 3-stage with 5 blocks per stage, while the point decoder has a 2-stage with 1 block per stage. We use 2,048 input point numbers \((N)\), 512 downsampled points \((M)\), 16 nearest neighbours \((k)\), 384 feature channels \((C)\) and an 80\% mask ratio. For the 2D model, we use CLIP~\cite{radford2021learning} pre-trained ViT-B/16~\cite{dosovitskiy2020image}, keeping its weights frozen during pre-training. We closely follow MAE~\cite{he2022masked} for the RGB image branch, where RGB images are divided into \(16 \times 16\) regular patches and 75\% masked before being processed by the ViT-B/16 encoder backbone.

%

ModelNet40~\cite{wu20153d}: A synthetic dataset comprising 12,311 3D objects categorized into 40 classes. The point clouds are generated by sampling 3D CAD models, with 9,843 objects used for training and 2,468 for testing. This dataset primarily focuses on clean and well-defined shapes. 

ScanObjectNN~\cite{uy2019revisiting}: A more realistic and challenging dataset derived from real-world indoor scene scans. It features 2,880 occluded and cluttered objects across 15 categories, with 2,304 samples for training and 576 for testing. This dataset better reflects real-world complexities, including noise and partial visibility. 

ShapeNetPart~\cite{yi2016scalable}: A synthetic ShapeNetPart dataset, selected from ShapeNet, comprises 16 object categories and 50 part categories, with 14,007 samples for training and 2,874 samples for validation. 

We conduct the experiments on a single NVIDIA GeForce RTX 3090 GPU (24GB) with a 2D pre-trained ViT-B/16 model and ImageNet-1K pre-trained MAE ViT-B/16 image encoder adopted from open-source and fine-tuning on ModelNet40 and ScanObjectNN datasets. The default settings for pre-training, linear SVM and full fine-tuning settings are shown in Tab.~\ref{tab:pretrain},~\ref{tab:linear_svm} and~\ref{tab:full-finetune}.

\textbf{Pre-training.} Tab.~\ref{tab:pretrain} details the pre-training setting on ShapeNet and ShapeNetRendering datasets. We pre-train RNDP-MAE for 300 epochs, with a batch size of 64 and a base learning rate of $10^{-3}$, using the ShapeNet dataset for the point cloud branch and 2D RGB-D images from ShapeNetRendering and projected ShapeNet point clouds for the RGB and depth image branch, respectively. AdamW optimizer with weight decay of $5 \times 10^{-2}$ is used, and a cosine learning rate scheduler with a 10 epochs warm-up is applied. No augmentation is performed for both image and point cloud inputs to maintain consistency across visible tokens. We empirically find that a masking ratio of 80\% and 75\% for the point cloud and RGB image branches is more appropriate, respectively. In addition, we linearly scale the base learning rate w.r.t the overall batch size, \(\text{lr} = \text{base learning rate} \times \text{batchsize} / 64\).

\begin{table}[h!]
\centering
\resizebox{\linewidth}{!}{
\begin{tabular}[t]{@{}lccr@{}}
\toprule
\textbf{Config} & \multicolumn{2}{c}{\textbf{Point Cloud Branch}} & \textbf{RGB Image Branch} \\ 
& \textbf{Point-M2AE}~\cite{zhang2022point} & \textbf{I2P-MAE}~\cite{zhang2023learning} & \textbf{Pre-trained MAE ViT-B/16~\cite{he2022masked}} \\ 
\midrule
pre-training dataset & \multicolumn{2}{c}{ShapeNet~\cite{chang2015shapenet}} & ShapeNetRendering~\cite{xu2019disn} \\
num points & \multicolumn{2}{c}{2048} & 2048 \\ 
optimizer & \multicolumn{2}{c}{AdamW~\cite{loshchilov2017decoupled}} & AdamW~\cite{loshchilov2017decoupled} \\ 
base learning rate & \multicolumn{2}{c}{1e-3} & 1e-3 \\ 
weight decay & \multicolumn{2}{c}{0.05} & 0.05 \\ 
batch size & \multicolumn{2}{c}{64} & 64 \\ 
learning rate schedule & \multicolumn{2}{c}{Cosine decay~\cite{loshchilov2016sgdr}} & Cosine decay~\cite{loshchilov2016sgdr} \\ 
warmup epochs~\cite{goyal2017accurate} & \multicolumn{2}{c}{10} & 10 \\ 
augmentation & \multicolumn{2}{c}{No} & No \\
contrastive loss weight \((\lambda_C)\) & \multicolumn{3}{c}{1e-4} \\
\bottomrule
\end{tabular}
}%
\caption{\textbf{Pre-training configuration on ShapeNet and ShapeNetRendering datasets.}}
\label{tab:pretrain}
\end{table}

\textbf{Linear SVM.} Tab.~\ref{tab:linear} details the liner SVM evaluation setting on the ModelNet40 and ScanObjectNN datasets. We evaluate RNDP-MAE’s transferability by features extracted from the frozen pre-trained point encoder and fit a simple linear support vector machine (SVM) classifier on the training split of the ModelNet40 (synthetic) and ScanObjectNN (real-world) datasets, without any full fine-tuning. We randomly sample 1024 points from each object for training and testing the classification results. 

\begin{table}[h!]
\centering
\resizebox{0.7\linewidth}{!}{%
\begin{tabular}[t]{@{}lcr@{}}
\toprule
\textbf{Config} & \textbf{ModelNet40} & \textbf{ScanObjectNN} \\ 
\midrule
num points & \multicolumn{2}{c}{1024} \\ 
optimizer & \multicolumn{2}{c}{AdamW} \\ 
base learning rate & \multicolumn{2}{c}{1e-3} \\ 
weight decay & \multicolumn{2}{c}{0.05} \\ 
batch size & \multicolumn{2}{c}{64} \\ 
learning rate schedule & \multicolumn{2}{c}{Cosine Decay} \\ 
warmup epochs & \multicolumn{2}{c}{10} \\ 
pre-training epochs & \multicolumn{2}{c}{300} \\ 
\bottomrule
\end{tabular}%
}
\caption{\textbf{Linear SVM evaluation configuration on ModelNet40 and ScanObjectNN datasets.}}
\label{tab:linear}
\end{table}

\textbf{Full Fine-tuning.}  Default settings for fine-tuning can be found in Tab.~\ref{tab:full-finetune} on ModelNet40 and ScanObjectNN datasets. After pre-training, we discard the RGB image branch, pre-trained image encoder \(f_i(\cdot)\) and projection head \(g_i(\cdot)\). All downstream tasks are performed on the pre-trained point encoder \(f_p(\cdot)\) as a feature extractor. We fit our feature extractor into different baselines while keeping the same training settings, except ModelNet40 voting for the modifications in the backbone feature extractor.

\begin{table}[h!]
\centering
\resizebox{\linewidth}{!}{%
\begin{tabular}[t]{@{}lcccr@{}}
\toprule
\textbf{Config} & \textbf{ModelNet40} & \multicolumn{3}{c}{\textbf{ScanObjectNN}} \\ 
& & \textbf{OBJ-BG} & \textbf{OBJ-ONLY} & \textbf{PB-T50-RS} \\ 
\midrule
num points & 1024 & \multicolumn{3}{c}{2048} \\ 
optimizer & AdamW & \multicolumn{3}{c}{AdamW} \\ 
base learning rate & 5e-4 & \multicolumn{3}{c}{5e-4} \\ 
weight decay & 0.05 & \multicolumn{3}{c}{0.05} \\ 
batch size & 32 & \multicolumn{3}{c}{32} \\ 
learning rate schedule & Cosine Decay & \multicolumn{3}{c}{Cosine Decay} \\ 
warmup epochs & 10 & \multicolumn{3}{c}{10} \\ 
fine-tuning epochs & 300 & \multicolumn{3}{c}{300} \\ 
fine-tuning dataset & ModelNet40 & OBJ-BG Split & OBJ-ONLY Split & PB-T50-RS Split \\ 
drop path rate & 0.1 & \multicolumn{3}{c}{0.1} \\ 
grad norm clip & 10 & \multicolumn{3}{c}{10} \\ 
\bottomrule
\end{tabular}%
}
\caption{\textbf{Full fine-tuning configuration on ModelNet40 and ScanObjectNN datasets.}}
\label{tab:full-finetune}
\end{table}

\section{Further Ablation Studies and Analysis}
\label{sec:further}

\textbf{Number of corresponding rendered RGB images.} We investigate the effect of the image branch on the multi-scale feature space by varying the number of rendered RGB images \((n)\). We select the rendered RGB image captured from different random directions. In case of more than one RGB image, we compute the average of all the projected visible token embeddings of RGB images to perform the multi-scale contrastive learning. Tab.~\ref{tab:rendered} reports the linear SVM classification results on ModelNet40, using different numbers of RGB images. Our approach, even with a single rendered 2D image captures the 3D-2D visual features to yield better linear object classification results. When more than one rendered image is used, the information extracted from RGB image modality becomes redundant, and the accuracy continues to drop. To conclude, our RNDP-MAE can establish 3D-2d correspondence between visible token embeddings from point clouds and RGB images using only one image and produce the optimal linear classification result.

\begin{table}[h!]
\centering
\resizebox{0.85\linewidth}{!}{%
\begin{tabular}{@{}l>{\columncolor{pink!20}}ccccr@{}}
\toprule
\textbf{No. of rendered} & \cellcolor{pink!20} & \multirow{2}{*}{2} & \multirow{2}{*}{3} & \multirow{2}{*}{4} & \multirow{2}{*}{5} \\
\textbf{RGB images} \((n)\) & \multirow{-2}{*}{\textbf{1}} \\
\midrule
\textbf{Linear SVM (\%)} & \textbf{93.9} & 93.8 & 93.4 & 93.5 & 93.2 \\
\bottomrule
\end{tabular}%
}
\caption{ \textbf{Linear classification results on ModelNet40 with varying number of rendered RGB images \((n)\).} RNDP-MAE with a single corresponding RGB image performs better than multiple rendered images. We choose \(n=1\) for all the experiments.}
\label{tab:rendered}
\end{table}

\textbf{Masking Techniques.} We applied 75\% random patch masking to the RGB image branch to capture random camera viewpoint variability. For the point cloud branch, we tested random and 2D-guided cluster masking (80\%), as benefited from leveraging depth maps (Tab.~\ref{tab:masking}). Our results showed that random masking for RGB and 2D-guided masking for point clouds achieved the best performance. 
Future work will explore complementary masking to further enhance performance.

\begin{table}[h!]
\centering
\resizebox{0.8\linewidth}{!}{
\begin{tabular}[t]{@{}lcr@{}}
\toprule
\multicolumn{2}{c}{\textbf{Masking Techniques}} & \textbf{Linear SVM (\%)} \\
\textbf{RGB Image Branch} & \textbf{Point Cloud Branch} & \\ \textbf{ShapeNetRendering}~\cite{xu2019disn} & \textbf{ShapeNet}~\cite{chang2015shapenet} \\
\midrule
Random & Random & 93.4 \\
\rowcolor{pink!10}
\textbf{Random} & \textbf{2D-guided} & \textbf{93.9} \\
\bottomrule
\end{tabular}%
}
\caption{\textbf{Performance comparison of different masking techniques used in the ShapeNetRendering and ShapeNet dataset.} Linear SVM results (\%) highlighting the impact of different combinations of RGB image and point cloud branches masking.}
\label{tab:masking}
\end{table}


\section{Qualitative Results}
\label{sec:qualitative}

\begin{figure*}[t!]
\centering
\begin{minipage}[t!]{0.49\textwidth}
\includegraphics[width=\linewidth]{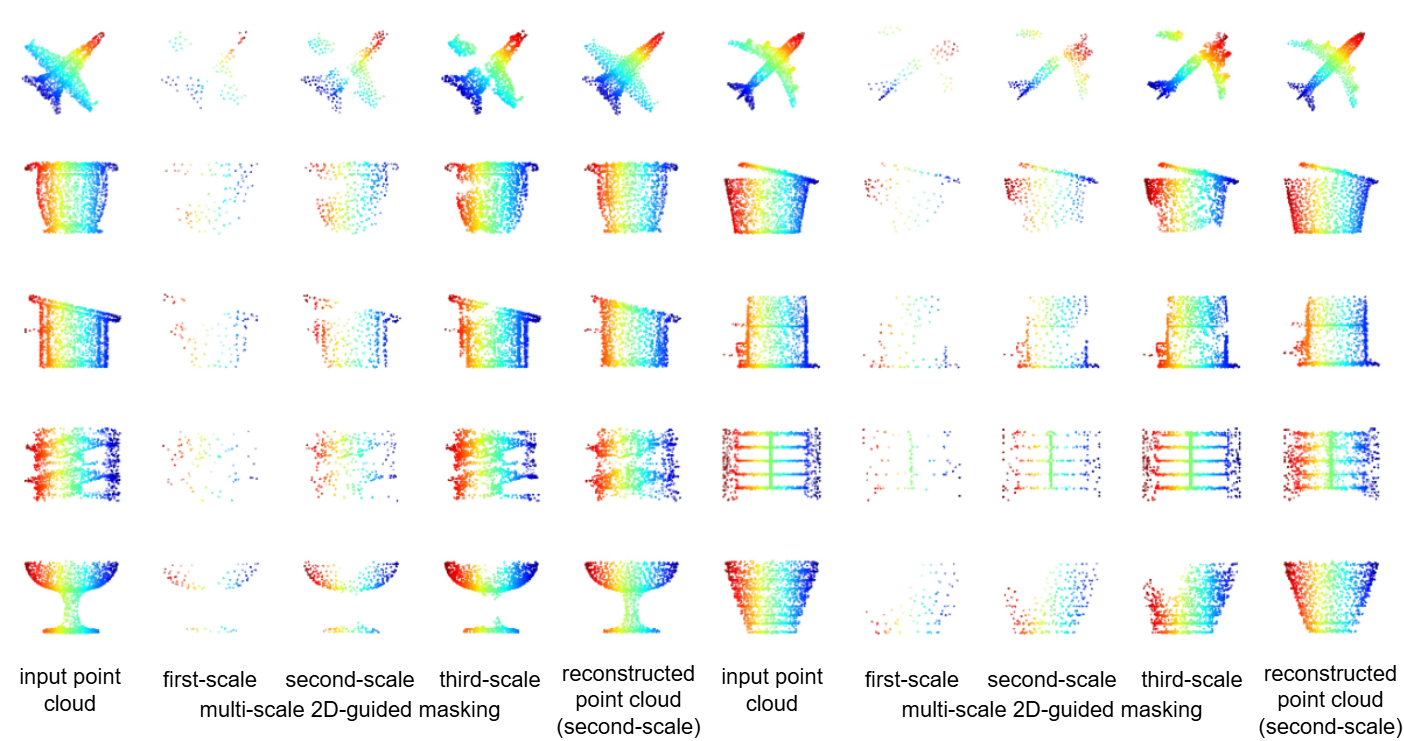}
\quad
\includegraphics[width=\linewidth]{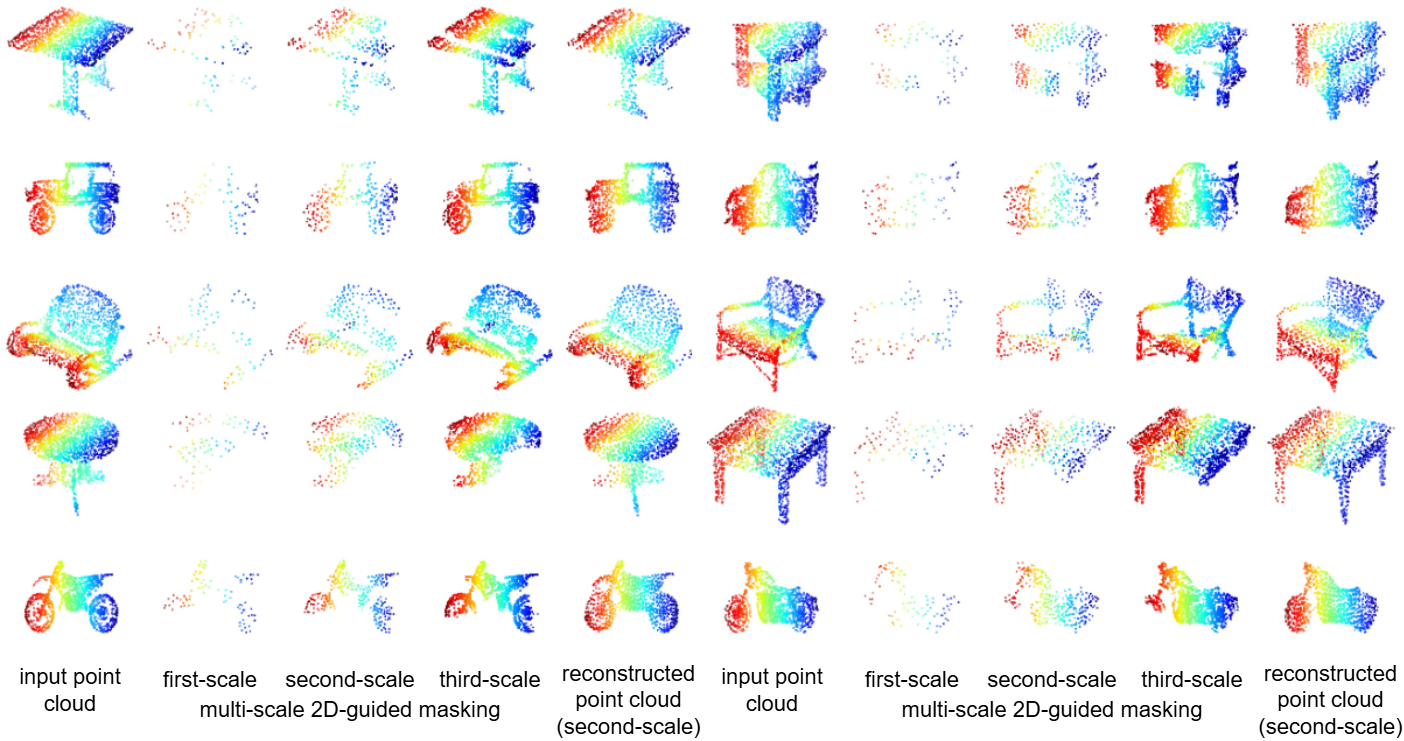}
\quad
\includegraphics[width=\linewidth]{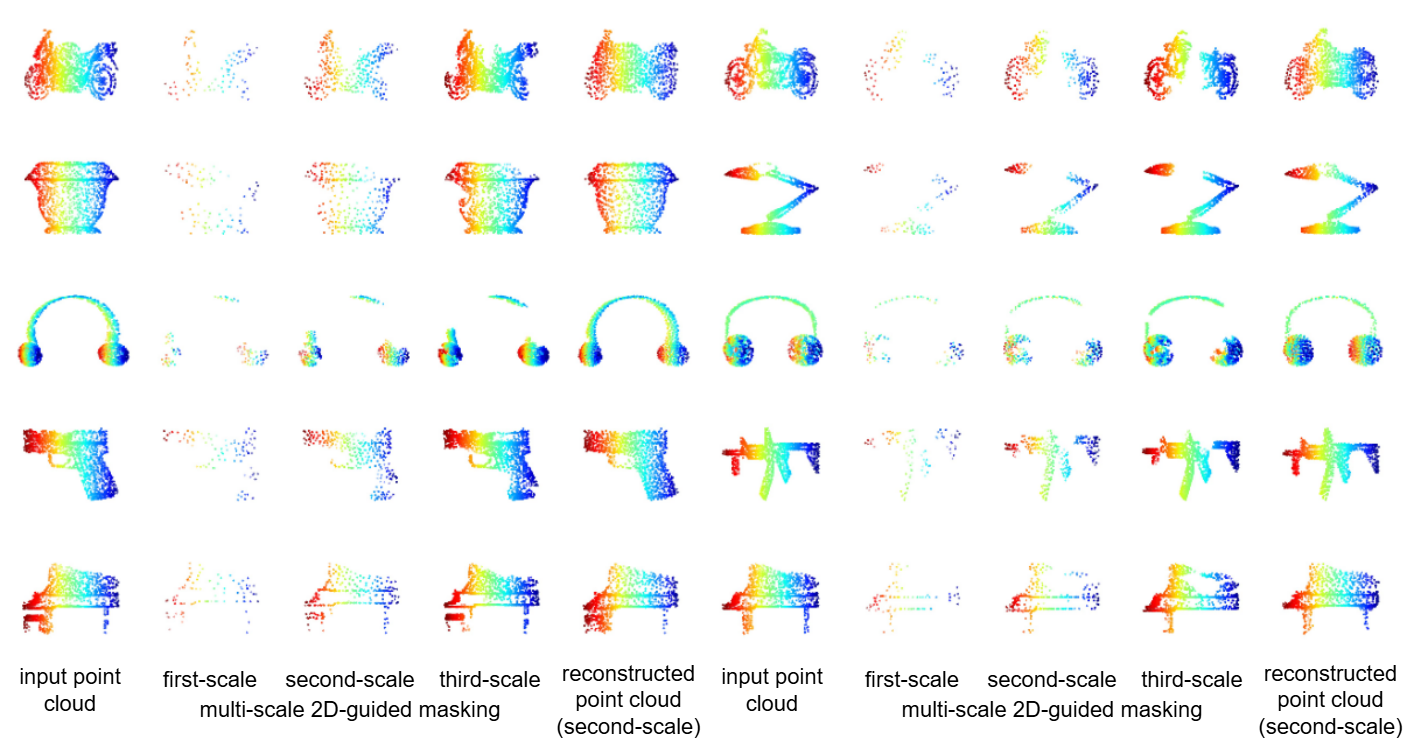}
\quad
\includegraphics[width=\linewidth]{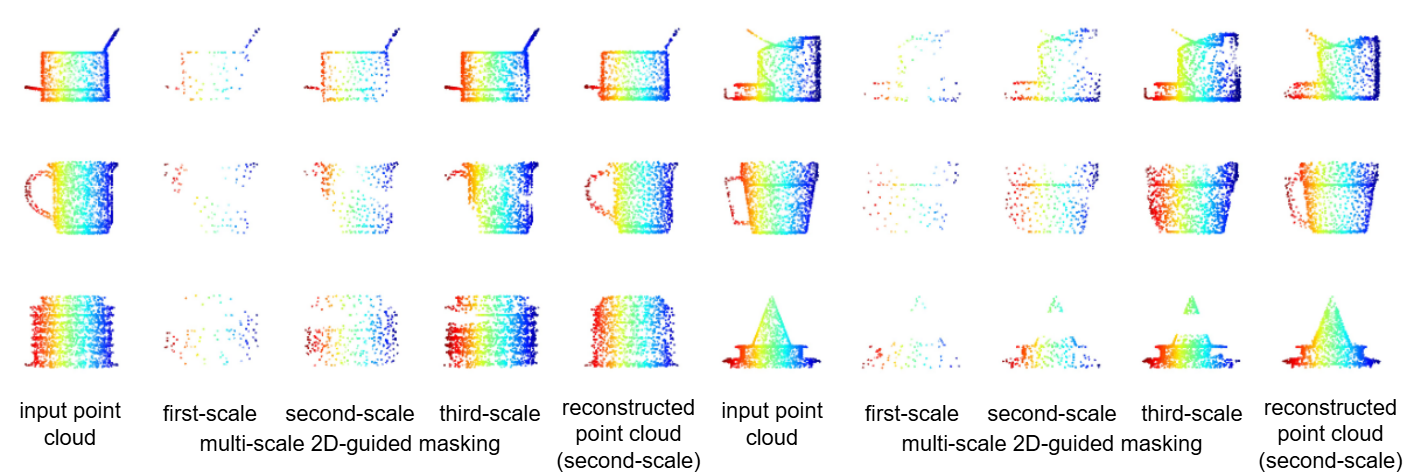}
\caption{\textbf{Visualization of multi-scale point cloud masking.} In each row, we visualize the input point clouds, their multi-scale (\emph{first-scale, second-scale, third-scale}) 2D-guided masked point clouds, and reconstructed 3D coordinates (\emph{second-scale}).}
\label{fig:scale}
\end{minipage}
\hfill
\begin{minipage}[t!]{0.49\textwidth}
\includegraphics[width=\linewidth]{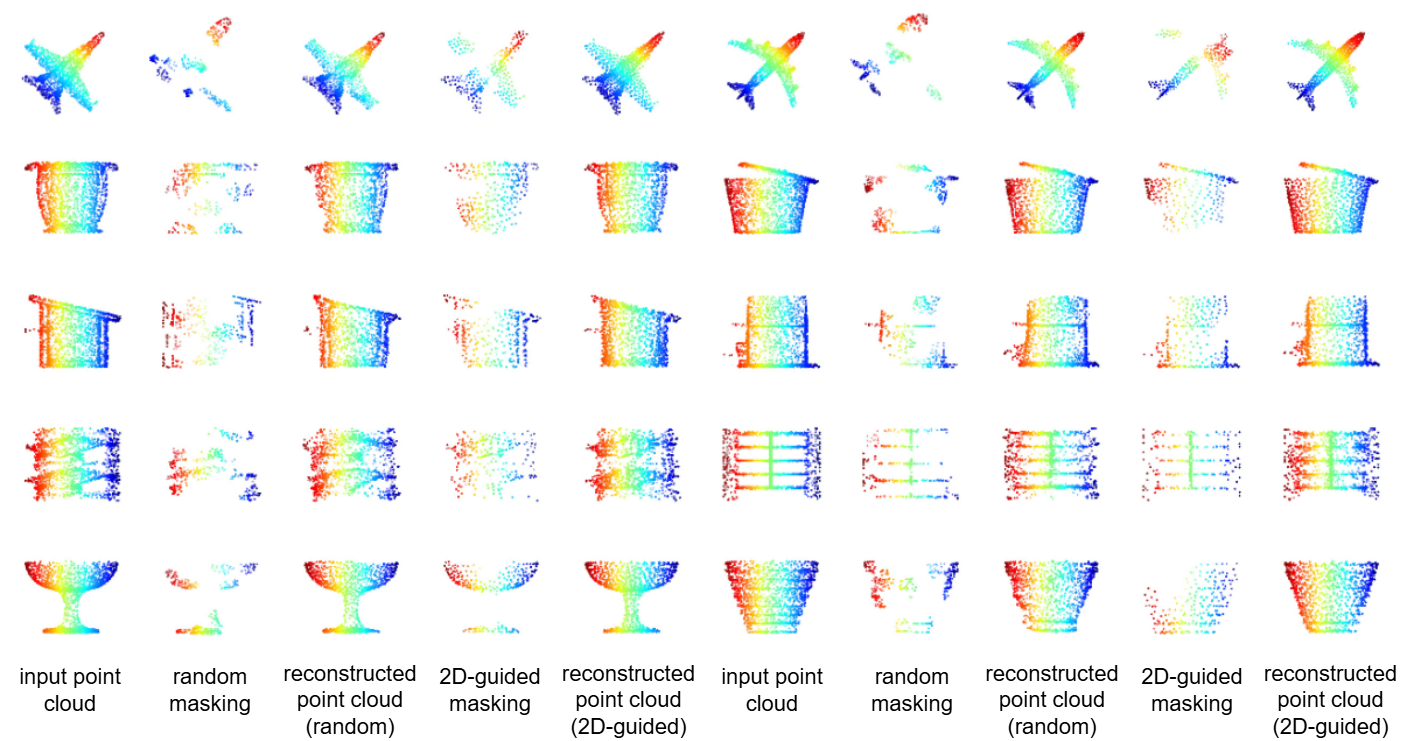}
\quad
\includegraphics[width=\linewidth]{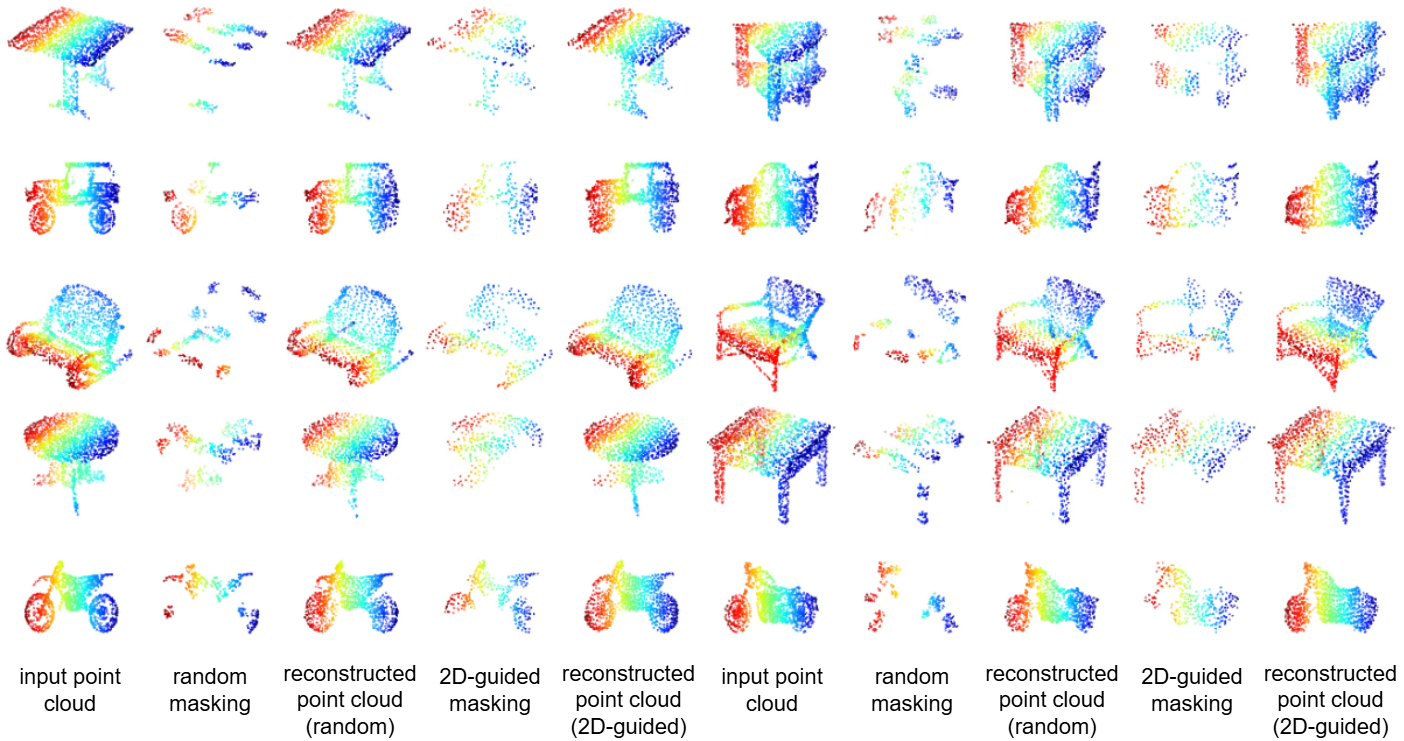}
\quad
\includegraphics[width=\linewidth]{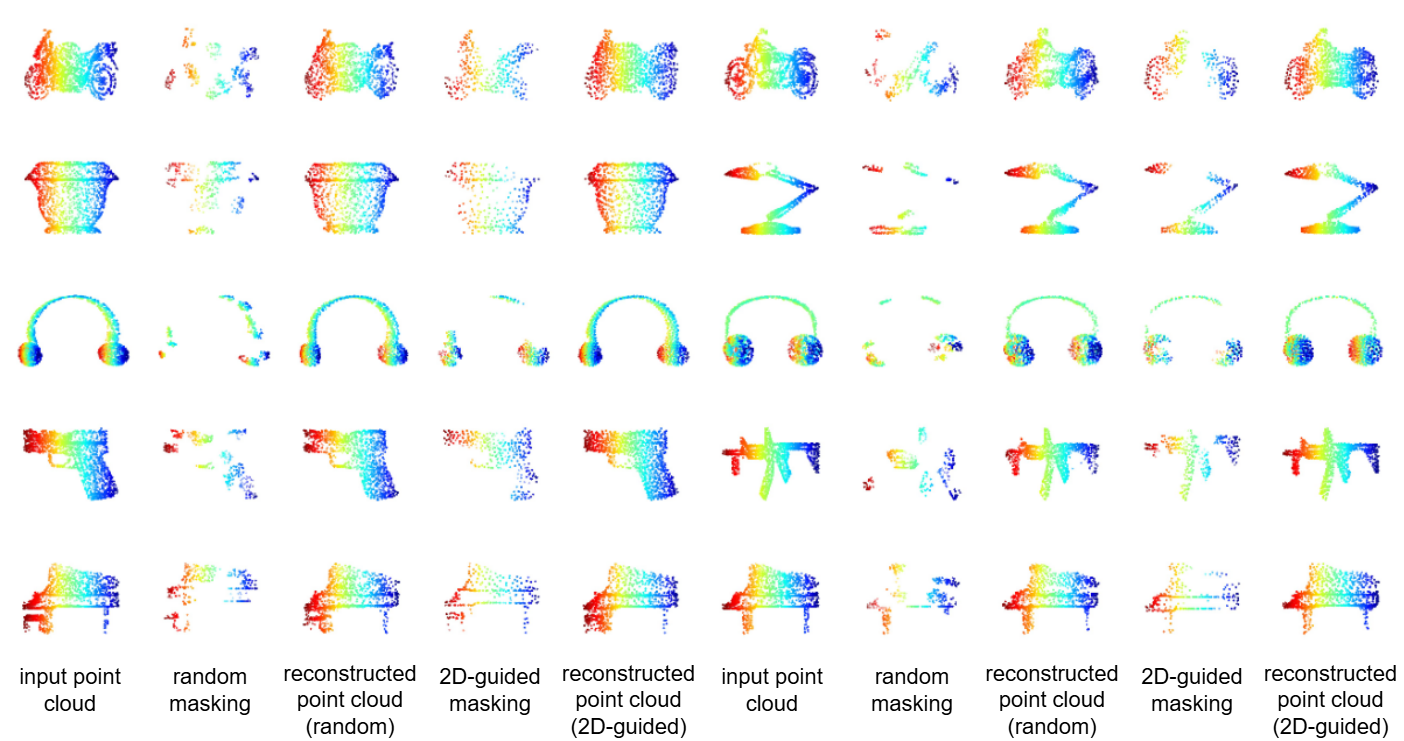}
\quad
\includegraphics[width=\linewidth]{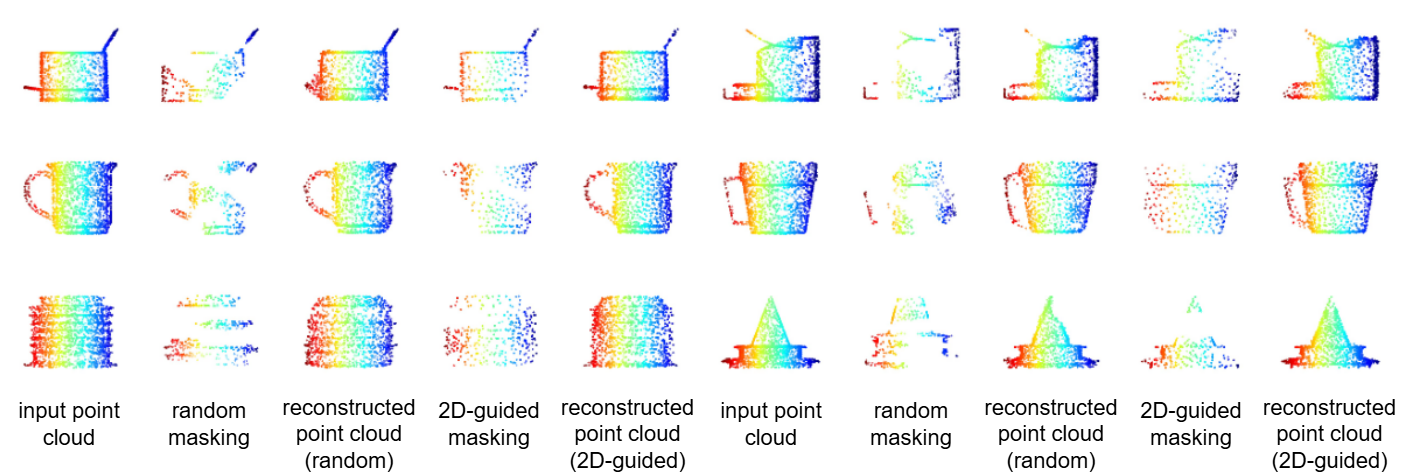}
\caption{\textbf{Visualization of random masking and 2D-guided masking.} Point cloud masking (4th column) guided with learned 2D semantic knowledge from depth data preserves more semantically important 3D structures than random masking (2nd column)}
\label{fig:guided}
\end{minipage}
\end{figure*}

Here, we will show the multi-scale 2D semantic-guided masking, differentiate random masking/2D-guided masking and visualize
reconstruction of point clouds and RGB images of our proposed RNDP-MAE framework on some randomly chosen additional samples from
ShapeNet and ShapeNetRendering test set to further understand.

\textbf{Multi-scale Masking.} To ease the understanding of multi-scale masking technique, we visualize the input point cloud, three-scale masked point clouds, and \emph{second-scale} reconstructed point cloud respectively in each column of Fig.\ref{fig:scale}. As shown multi-scale masking strategy can represent different levels of geometric details and semantics for point clouds. We observe the visible positions of masked point clouds consistent across scales, which is crucial for our multi-scale contrastive learning.

\textbf{2D-guided masking.} In Fig.~\ref{fig:guided}, we visualize the input point cloud, random masking, its reconstructed 3D coordinates, 2D-guided masking, and its reconstructed 3D coordinates.

\begin{figure}[t!]
\centering
\includegraphics[width=\linewidth]{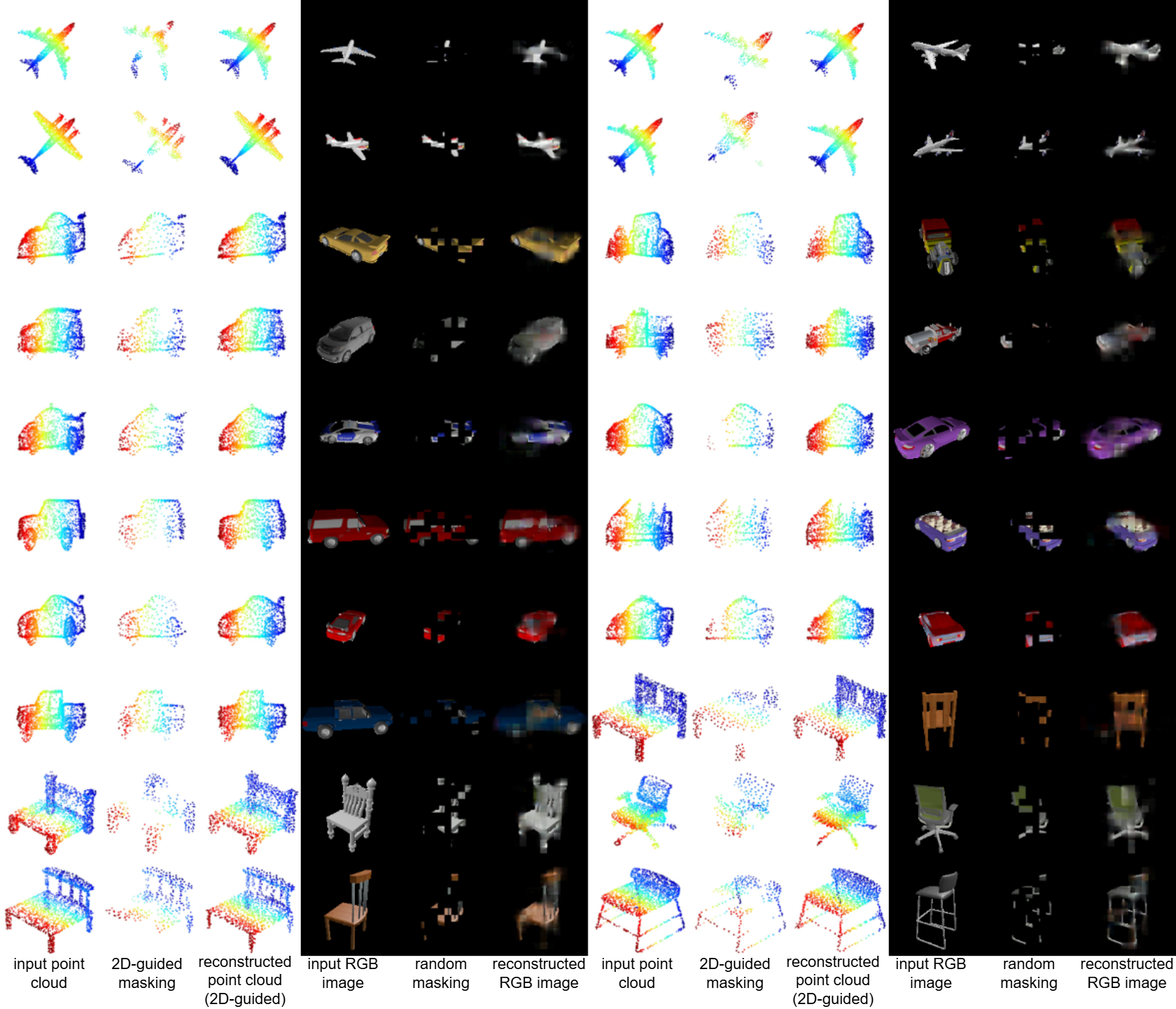}
\quad
\includegraphics[width=\linewidth]{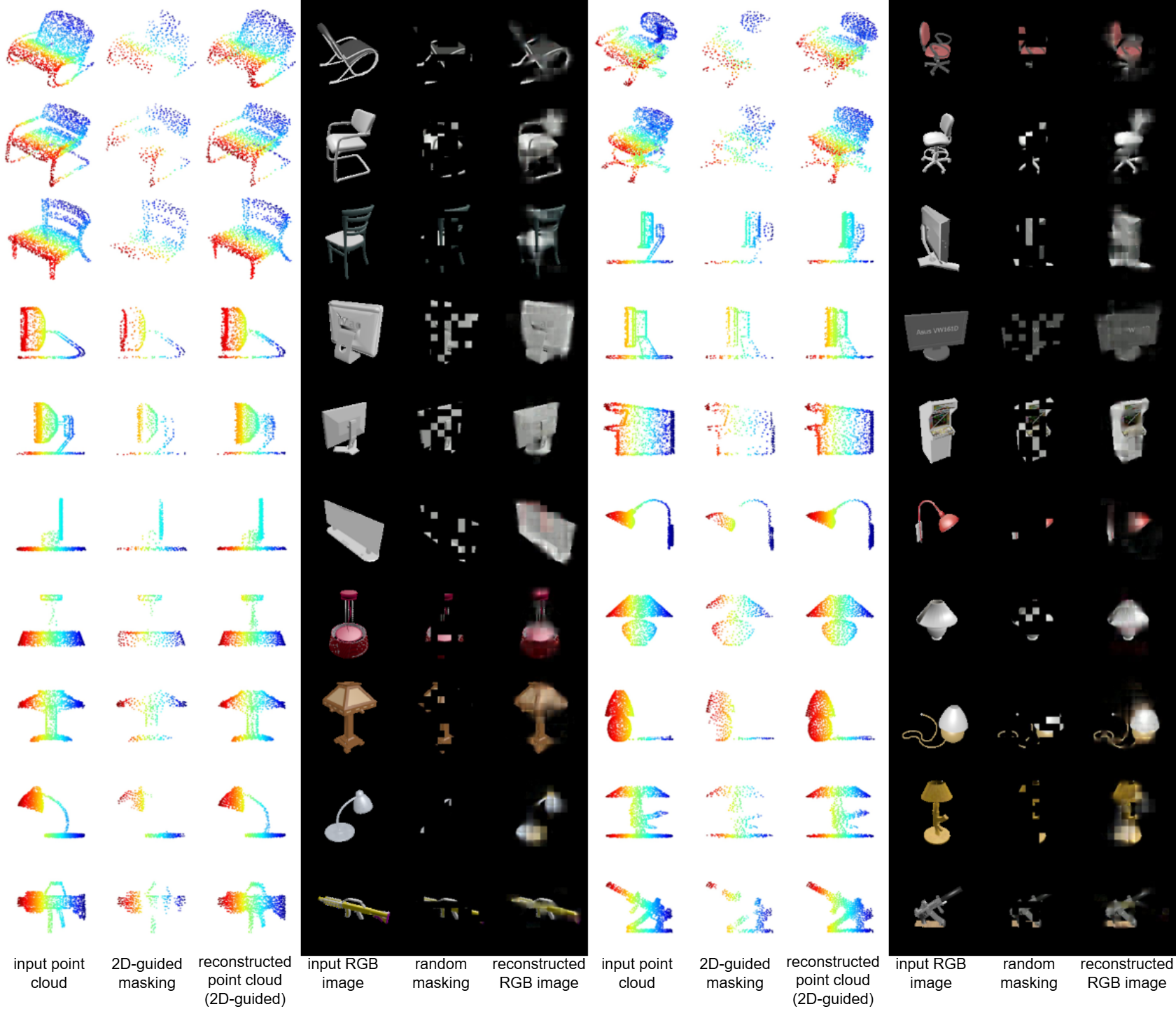} 
\quad
\includegraphics[width=\linewidth]{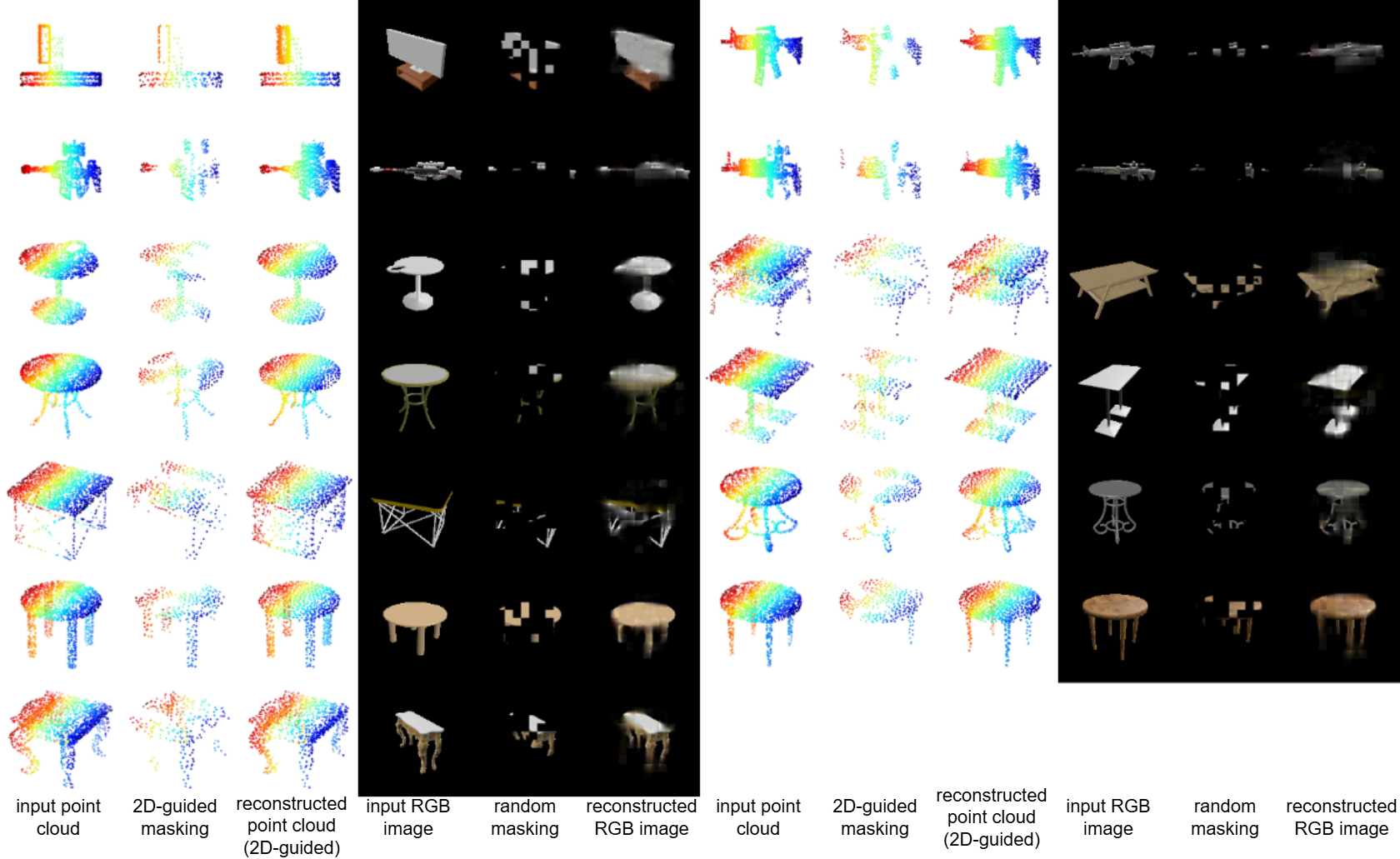}
\caption{\textbf{Reconstruction visualization of point clouds and corresponding RGB images.} Our RNDP-MAE is pre-trained with 80\% and 75\% masking ratio for both the point cloud branch and RGB image branch.}
\label{fig:reconnstructed}
\end{figure}

\textbf{Reconstruction Results.} In Fig.~\ref{fig:reconnstructed}, We provide more examples of reconstruction visualizations. RNDP-MAE reconstructs masked point clouds and images with clear reconstructions reflecting part semantic understanding.

\end{document}